\documentclass[twocolumn,runningheads]{svjour3}

\usepackage{amssymb}
\usepackage{graphicx}

\usepackage{amsmath,amssymb,amscd} 
\def\bbbr{{\mathbb R}} 
\def\bbbz{{\mathbb Z}}

\newcommand{\argmax}{\operatorname{argmax}}
\newcommand{\relu}{\operatorname{ReLU}}

\usepackage{url}

\usepackage{xcolor}
\usepackage{natbib}
\usepackage{graphicx}
\usepackage{subcaption} 
\usepackage{float}
\usepackage[switch]{lineno}
\usepackage{comment}

\def\maximum{\scriptsize\mbox{max}}

\def\logsumexp{\scriptsize\mbox{logsumexp}}

\def\norm{\scriptsize\mbox{norm}}

\journalname{arXiv preprint manuscript No.}

\begin{document}


\title{Similarity-covariant Gaussian derivative residual networks for joint generalisation over scales and
  image orientations%
\thanks{The support from the Swedish Research Council (contract 2022-02969) is gratefully acknowledged.}}

\titlerunning{Scale-rotation invariant Gaussian derivative residual networks}

\author{Andrzej Perzanowski and Tony Lindeberg}

\institute{Andrzej Perzanowski (corresponding author)\\ amper@kth.se \medskip \\           
                Tony Lindeberg\\ tony@kth.se \medskip \\
                Computational Brain Science Lab,
                Department of Computational Science and Technology,
                KTH Royal Institute of Technology,
                SE-100 44 Stockholm, Sweden.}

              \date{}
              
\maketitle

\begin{abstract}
  Regular non-covariant deep networks often fail to recognise objects
  at scales and for orientations that are not spanned by the training data.
  Here, we introduce provably similarity-covariant Gaussian derivative
  residual networks (SimGaussDerResNets) and show that they allow
  for generalisation to previously unseen scales and image orientations.

  The network architecture combines scale-normalised and steerable
  Gaussian derivative layers across multiple scale and orientation
  channels with shared weights, with combined orientation pooling
  and scale pooling over the channels to obtain provably invariant
  responses with respect to the tasks of image classification or
  object detection. According to the continuous formulation,
  the architecture is provably both covariant and invariant under
  (direct) similarity transformations, whereas the proposed discrete
  implementation provides approximations in these respects.
  
  To improve the computational efficiency of deep networks
  based on Gaussian derivative layers, we here introduce
  spatial subsampling stages between the residual blocks,
  in a manner inspired by the notion of hybrid pyramids.
  By experiments on the existing rescaled Fashion-MNIST, 
  CIFAR-10 and STL-10 datasets, we demonstrate that this
  has only minor influence on the scale generalisation properties.

  The composed network is then evaluated on a newly introduced variant of the
  Fashion-MNIST dataset, with copies of its test set created to
  systematically cover objects of different sizes and orientations
  that have not been seen during training, and with a much denser
  sampling of the image orientations than considered in previous
  similarity-covariant networks.
  On this benchmark, the SimGaussDerResNets achieve good accuracy,
  as well as quite strong scale and orientation generalisation and
  selection properties.
  
\end{abstract}

\section{Introduction}
\label{sec-introduction}

Images acquired from natural environments may exhibit substantial 
and a priori unknown variabilities, as arising from geometric image
transformations. In this work, we focus on (i)~spatial translations,
(ii)~spatial scale changes, as caused by differences in object size
or in variations in the distance from the camera, and
(iii)~rotations, as may arise in aerial or satellite images of objects
on the ground, or in medical images.

While traditional ResNet architectures
(He et al.\ \citeyear{HeZhaRenSun16-CVPR,HeZhaRenSun16-ECCV})
with their extensions to EfficientNet
(Tan and Le \citeyear{TanLe19-ICML})
and ConvNeXt
(Liu et al. \citeyear{liu2022-convnext-CVPR},
Woo et al. \citeyear{WooDebHuCheLiuKweXi23-CVPR})
are designed to handle spatial translations due to 
the built-in translation equivariance of the convolution
operations, by default, such networks are not able to reliably
extrapolate to scaling and orientation variations that 
have not been seen during the training process.
The reason for this is that, as shown by
Domingos (\citeyear{Dom20-arXiv}) and
Courtois et al. (\citeyear{CurMorAri23-arXiv}),
a regular non-covariant/non-equivariant deep
network can merely perform interpolation between the training data,
and not extrapolation or generalisation.
Therefore, regular ResNets have to resort to learning these additional
symmetries directly from image data, then often with the aid of data
augmentation methods (Zhong et al.\ \citeyear{ZhoZhoWang25-NPL}),
which are applied as part 
of the training protocol to increase the variabilities in the training data.

A more principled way to include prior knowledge about scale and rotation 
symmetries in convolutional deep networks is based on the framework
of geometric deep learning  
(Bronstein et al.\ \citeyear{BroBruCohVel21-arXiv},
Gerken et al.\ \citeyear{GerAroCarLinOhlPetPer23-AIRev}), 
through the incorporation of explicit covariance or equivariance%
\footnote{According to its literal meaning, the notion of equivariance
  constitutes a more strict criterion than covariance, with the output
  of an equivariant operator transforming in the same way as the
  group action on the input,  while the output of a covariant operator
  may in large follow the group action of the same group, but additionally
  allow for a certain flexibility, for example, with an additional
  multiplication of the output with a scalar factor, which may then
  depend on the parameter(s) of the transformation group.}
properties with respect to these 
transformations at the architectural level.

In this work, we will extend the inductive bias of conventional
convolutional networks (CNNs) by constraining the feature
representations to  transform in a consistent and predictable
manner under joint scaling and rotation transformations,
with the aims of improving the sample efficiency and removing the need to 
independently perform training over transformed input data.

Specifically, we here focus on the ability of covariant deep
networks to {\em generalise\/} across wide ranges of variabilities of these
image transformations, motivated by the desire that it
should not be necessary to see an object from all distances and for
all image orientations first, in order to be able to recognise it.

Instead, we here focus on the goal that seeing an object from a
single distance and at a single orientation should be sufficient for a
deep network to later be able to recognise the same object at
arbitrary sizes and arbitrary orientations, thus without any 
need to re-learn the same structure from different views.

This is similar to the way that humans can inspect an object they have
never seen before at one pose from a single distance and still be able
to recognise it from other distances in a zero-shot fashion.
The extension to rotation-invariant object recognition does, however,
go beyond the abilities of human recognition, as can be noted from the
fact that it may be substantially harder for a human to recognise an
object that is upside-down.

For the purpose of combined scale generalisation and rotation 
generalisation, the notions of scale-covariant/\-scale-equivariant vs.\
rotation-covariant/rotation-equi\-variant architectures have each been
studied in the deep learning literature in the context of image 
classification, although predominantly separately.
Neural networks with provable 
scale covariance and scale invariance
have been developed by 
Worrall and Welling (\citeyear{WorWel19-NeuroIPS}), 
Bekkers (\citeyear{Bek20-ICLR}), 
Sosnovik et al.\ (\citeyear{SosSzmSme20-ICLR}, \citeyear{SosMosSme21-BMVC}), 
Lindeberg (\citeyear{Lin20-JMIV,Lin22-JMIV}),
Jansson and Lindeberg (\citeyear{JanLin22-JMIV}), 
Zhu et al.\ (\citeyear{ZhuQiuCalSapChe22-JMLR}),
Zhan et al.\ (\citeyear{ZhaSunLi22-ICCRE}),
Barisin et al.\ (\citeyear{BarAngSchRed24-SIIMS}),
Pant et al.\ (\citeyear{pant2024-hmax-CCN}) and 
Perzanowski and Lindeberg (\citeyear{PerLin25-JMIV,PerLin26-JMIV}),
as well as earlier contributions aiming towards scale invariance by
Xu et al.\ (\citeyear{XuXiaZhaYanZha14-arXiv}),
Kanazawa et al.\ (\citeyear{KanShaJac14-arXiv}),
Marcos et al.\ (\citeyear{MarKelLobTui18-arXiv}) and
Ghosh and Gupta (\citeyear{GhoGup19-arXiv}).

Likewise, a substantial body of work has been dedicated to the 
development of rotation-covariant networks, with some influential 
works including networks based on wavelet scattering transforms 
by Bruna and Mallat (\citeyear{BruMal13-PAMI}),
parallel processing of rotated image copies by
Dieleman et al.\ (\citeyear{DieWilDam15-MNRAS}) and
Laptev et al.\ (\citeyear{LapSavBuhPol16-CVPR}),
convolutions with rotated filter copies with orientation pooling
by Marcos et al.\ (\citeyear{MarVolTui16-ICPR}),
Vector Field Networks by Marcos et al.\
(\citeyear{MarVolKomTui17-ICCV})
and complex-valued (circular harmonic) steerable filters 
by Worrall et al.\ (\citeyear{WorGarTurBro17-CVPR}). 
The main frameworks that are also capable of handling more 
general symmetry groups, beyond rotations, include group 
convolutions as proposed for deep networks by
Cohen and Welling (\citeyear{CohWel16-ICML}) and
Cohen et al.\ (\citeyear{CohGeiWei19-NIPS}) and steerable 
representations as used by Cohen and Welling (\citeyear{CohWel17-ICLR}) and
Weiler and Cesa (\citeyear{WeiCes19-NIPS}). 

More recently, joint scale-rotation-translation networks have also been explored.
Gao et al.\ (\citeyear{Gao22-deformation-arxiv}) used joint group 
convolutions combined with a filter expansion using only low-frequency 
spatial basis components for improved deformation robustness. 
Sun and Blu (\citeyear{Sun23-empowering-arxiv}) defined a 
convolution-inspired operation together with a complex-valued filter 
representation providing a basis covariant with respect to rotations and 
scaling transformations as a computationally efficient alternative to 
standard group convolutions. Yang et al.\ (\citeyear{Yang23-MIDL}) used
rotated and rescaled copies of filters based on the steerable Gaussian 
N-Jet for image segmentation tasks.
Zhang and Sundaramoorthi (\citeyear{ZhaSun25-OpenReview})
introduced a similarity-equivariant network constructed from basis 
functions of the analytical Fourier-Mellin transform.

Such built-in symmetry priors may be useful in handling out-of-distribution
samples. These previous works, however, evaluate the generalisation to
scales and orientations not previously seen during training only
in terms of the pooled effects over the set of all image
transformations. Here, we on the other hand characterise
separately how the generalisation performance depends on the
parameters of the image transformations.
Specifically, those experiments are performed on comparably
simple datasets such as the RST-MNIST with 
uniformly sampled random transformations in the test set, or with limited 
scale variability settings, as exemplified by the RS-STL10 dataset, see 
Gao et al.\ (\citeyear{Gao22-deformation-arxiv}) and Sun and Blu (\citeyear{Sun23-empowering-arxiv}). 

In previous work, we have developed a Gaussian derivative residual 
network (GaussDerResNet) architecture (Perzanowski and 
Lindeberg \citeyear{PerLin26-JMIV}).
This is a scale-invariant ResNet-like 
network based on scale-normalised scale-space primitives in terms of
Gaussian derivatives with pooling over multiple scale channels,
that can generalise very well to out-of-distribution scales. 

In this paper, we will demonstrate that the 
computational primitives in GaussDerResNets can be modified to 
also handle joint variabilities in scale and orientation in
a theoretically well-defined manner, with an associated
computationally efficient discrete implementation of
steerable directional derivatives.
This enables us to extend the GaussDerResNet architecture to become 
covariant with respect to the similarity group. Through the principled 
extension to a multi-scale-orient\-ation-channel architecture,
we thereby achieve joint scale-orientation-translation invariance that 
is demonstrated to lead to good classification performance 
on objects at scales and orientations that are not 
spanned by the training data.

To characterise the generalisation performance over joint
scaling transformations and rotations, we also introduce a new image dataset
with its test set systematically extended with wider 
ranges of scales and denser sets of image orientations
compared to previously used datasets.
As will be demonstrated in the experiments to be presented later, such
extensions to wider scale ranges and denser sets of image orientations
are really necessary to appropriately characterise the scale and
orientation generalisation properties of the jointly
scale-orientation-invariant networks.

As a mechanism for improving the computational efficiency of these
networks, we will also complement the previous use of the closely related 
Gaussian derivative networks (GaussDerNets) in Lindeberg (\citeyear{Lin22-JMIV})
with a spatial subsampling operation, which we demonstrate
can be used with only a minor loss in scale generalisation
performance.

In these ways, we will demonstrate how it is possible to (i)~extend the
previous notion of GaussDerNets, via the notion of GaussDerResNets, to
deep networks based on Gaussian derivative operators that are provably
covariant and invariant under joint scaling and rotation
transformations, and with (ii)~good ability to generalise to new scales and
image orientations that are not spanned by the training data.

\subsection{Contributions and novelty}
\label{sec-contributions-and-novelty}

The main contributions of this paper comprise:
\begin{itemize}
\item
  extension of the previous scale-covariant GaussDerResNet
  architecture to a similarity-covariant SimGaussDerResNet
  architecture, which allows for joint scale and rotation covariance
  and invariance properties under (direct) similarity transformations,
\item
  formal proofs of joint scale and rotation covariance properties
  for a fully continuous model of both the image data and the
  scale and orientation channels,
\item
  a discrete implementation based on a computationally efficient way
  of computing directional derivatives over multiple orientations in a
  much more efficient way compared to explicit separate filters for
  each image orientation, 
\item
  the extension of Gaussian-derivative-based deep networks with a
  spatial subsampling/hybrid-pyramid efficiency mechanism towards
  coarser levels of scale and at higher layers in the hierarchy, and
\item
  experimental evaluation of the joint scale and orientation
  generalisation properties of the SimGaussDerResNet architecture
  on a new version that is both rescaled and reoriented 
  of the Fashion-MNIST dataset, with copies of its test set created to
  systematically cover objects of different sizes and orientations
  that have not been seen during training.
\end{itemize}

\section{Related work}

Classical scale-space methods, which are based on Gaussian 
derivative operators and derived from the diffusion equation, 
have been widely developed for multi-scale image processing,
see Iijima (\citeyear{Iij62}),
Koenderink (\citeyear{Koe84-BC}),
Koenderink and van Doorn (\citeyear{koenderink:92}),
Lindeberg (\citeyear{Lin93-Dis,Lin10-JMIV}) and
Weickert et al.\ (\citeyear{WeiIshImi99-JMIV})
with a large number of successful applications in classical computer vision,
see {\em e.g.}
Lindeberg (\citeyear{Lin97-IJCV,Lin98-IJCV}),
Schiele and Crowley (\citeyear{SchCro00-IJCV}),
Mikolajczyk and Schmid (\citeyear{MikSch04-IJCV}),
Lowe (\citeyear{Low04-IJCV}),
Bay et al. (\citeyear{BayEssTuyGoo08-CVIU})
and Tuytelaars and Mikolajczyk (\citeyear{TuyMik08-Book}).

Similar to such scale-space approaches, the roto-scale equivariant 
U-Net proposed in Yang et al.\ (\citeyear{Yang23-MIDL}) for image 
segmentation tasks uses filters based on the steerable rotationally 
symmetric Gaussian N-Jet and scale-orientation-channels.
The approach for jointly scale- and rotation-covariant networks,
that we will develop here, however, uses scale-normalised derivatives and
central difference operators for separable convolutions, residual 
connections and well-defined spatial subsampling stages.

Beyond a steerable rotationally symmetric Gaussian derivative basis, 
a more general family of axiomatically determined receptive fields
that are covariant to geometric transformations can be obtained
from affine Gaussian derivatives (Lindeberg \citeyear{Lin25-JMIV}),
and which constitute a main component of the extended affine 
scale-space framework. Affine-covariant continuous hierarchical 
networks have been defined in Lindeberg (\citeyear{Lin20-JMIV}), 
by merging biological receptive fields, based on functional models 
of complex cells in the visual cortex, resulting in handcrafted artificial 
neural networks formulated based on a scale-space framework.

Equivariance to joint scaling transformations and rotations and even 
more general Lie groups, such as the similarity or affine groups, 
has been explored in the deep learning literature in recent years.
Early attempts for handling such symmetry transformations in a 
principled manner include the work by Sifre and Mallat 
(\citeyear{SifMal13-CVPR}) using the wavelet scattering 
transform and by Gens and Domingos (\citeyear{GenDom14-NIPS}) 
using kernel interpolation with iterative Lucas-Kanade-based 
alignment.

A more recent prominent direction aims at designing networks 
that are (approximately) equivariant to continuous groups with a smooth structure. 
Bekkers (\citeyear{Bek20-ICLR}) expands group convolutions 
in a generalised Lie log-map shifted and scaled B-spline basis. 
Finzi et al.\ (\citeyear{FinStaIzmWil20-ICML}) introduce a multi-layer perceptron
parametrised Lie group convolution based on the standard Haar 
measure (on the Lie group), with the integral computed using a 
Monte-Carlo based estimator, applicable to non-grid defined data, 
however, the full network is limited to Lie groups that have 
surjective exponential maps. MacDonald et 
al.\ (\citeyear{MacRamLuc22-CVPR}) generalise the Lie group 
convolution to any finite-dimensional Lie group by performing the 
integral directly on the Lie algebra together with a domain restriction, 
enabling compatibility with affine and homography groups.
Mironenco and Forr{\'e} (\citeyear{MirFor24-ICLR}) greatly 
improve the memory efficiency of the Lie group convolution by 
decomposing the symmetry group into simpler subgroups, 
simplifying the parameterisation of the kernels and allowing for 
factorisation of the Haar measure, enabling more efficient 
integration using Monte Carlo simulation. To reduce the computational 
cost, Knigge et al.\ (\citeyear{KniRomBek22-ICML}) 
proposed to use separable Lie group convolutions, with kernels 
parametrised by multi-layer perceptrons using periodic activation 
functions (SIRENs), focusing on similarity equivariance.
The Lie group convolution has also been used in Qiao et 
al.\ (\citeyear{Qiao25-NN}) for the more limited case of 
roto-scale equivariance.

Other approaches to achieving affine equivariance exist. Recent 
work by Li et al.\ (\citeyear{LiQiuYuxHeLin24-CVPR, 
LiQiuChenLin25-ICLR, LiQiuChenHeHuLin26-NeurIPS}) uses 
differential invariant based methods to construct networks 
covariant with respect to the action of affine or projective groups.

Both scale-space and partial differential equation (PDE)
approaches are closely related, motivating 
the work by Smets et al.\ (\citeyear{SmePorBekDui23-JMIV}) and 
Bellaard et al.\ (\citeyear{BellSak-2025-JMIV}) on constructing PDE 
solver based deep networks capable of generating scale-spaces, 
in a way that extends group-equivariant CNNs. These architectures 
can even be extended into orientation-position space, see Sherry et 
al.\ (\citeyear{SheSchDui26-JMIV}), but at the cost of no longer 
generating a scale space. 
ResNets themselves can be interpreted as numerical discretisations 
of PDEs, see Ruthotto and Haber (\citeyear{RutHab20-JMIV}),
Lu et  al.\ (\citeyear{lu2018-PMLR}) and Alt et al.\ (\citeyear{alt2023-JMIV}). 
The connection between differential equation interpretation of 
ResNets and scale-spaces has also been explored by Tomen 
et al.\ (\citeyear{TomPinGem21-ICML}) and by Perzanowski and Lindeberg 
(\citeyear{PerLin26-JMIV}).

Gaussian N-Jets have also been used as a basis 
for learned effective filters in several deep 
networks closely related to scale-space methods, 
see Jacobsen et al.\ (\citeyear{JacGemLouSme16-CVPR}),
Pintea et al.\ (\citeyear{PinTomGoeLooGem21-IP}),
Penaud-Polge et al.\ (\citeyear{PenVelAng22-ICIP}),
Gavilima-Pilataxi and Ibarra-Fiallo (\citeyear{GavIva23-ICPRS}),
Basting et al.\ (\citeyear{Basting-2024-IJCCV}) and Sangalli et 
al.\ (\citeyear{SanBluVelAng22-BMVC}, \citeyear{SangaliBluVel22-ICIP}). 

Other structured attempts at handling geometric transformations 
in deep networks, without strict equivariance guarantees, 
have also been considered. Already trained models can be 
made more equivariant through insertion of canonicalisers 
satisfying symmetry conditions, as considered by
Kaba et al.\ (\citeyear{KabMonZhaBenRav23-ICML}), 
Mondal et al.\ (\citeyear{MonPanKabMudRav23-NeurIPS}) and
Rahman et al.\ (\citeyear{RahYanCheHaoJiaLimYeh25-ICCV}). 
Earlier related work on Spatial Transformer Networks uses 
network modules that learn a global feature map warping into 
a canonical representation, see
Jaderberg et al.\ (\citeyear{JadSimZisKav15-NIPS}) and
Esteves et al.\ (\citeyear{EstAllZhoDan18-ICLR}).
Such warping of feature maps does, however, not guarantee true
invariance properties, as shown by
Finnveden et al.\ (\citeyear{FinJanLin21-ICPR})
and Jansson et al.\ (\citeyear{JanMayFinLin20-arXiv}).

More local versions of such approaches include deformable convolutions, 
which augment standard convolution operations with learned 
offsets, see Dai et al.\ (\citeyear{DaiHaoYuw17-ICCV}), warped convolutions 
by Henriques and Vedaldi et al.\ (\citeyear{HenVed17-ICML}), which apply 
a learned constant image warp of a predefined form before standard 
convolutions, and the networks based on adaptive receptive fields
by Jia et al.\ (\citeyear{JiaBraTuyGoo16-NIPS}).
The capsule-based networks 
by Hinton et al.\ (\citeyear{HinSabFro18-ICLR}) provide a different 
approach to standard equivariance, based on routing among capsule 
layers, where capsules are groups of neurons that characterise 
properties of specific object parts.

Alvez et al.\ (\citeyear{AlvFurLan26-PRE}) propose inductive biases 
that improve extrapolation abilities of scale-invariant networks for 
physical processes with scale symmetries.

Finally, the Gaussian scale-space framework is also 
closely linked to the concept of image pyramids 
(Burt and Adelson \citeyear{BA83-COM},
Crowley and Stern \citeyear{Cro84-dolp}), which in the context of 
deep convolutional networks is related to using spatial subsampling 
methodology, for which we will use the hybrid pyramid representation framework 
by Lindeberg and Bretzner (\citeyear{LinBre03-ScSp}) and
Lindeberg (\citeyear{Lin17-arXiv-discaff}) to unify these two
concepts.

Connections between deep networks and pyramids have also been previously studied 
in the context of object detection networks, using explicit pyramids by
He et al.\ (\citeyear{HeZhaRenSun15-PAMI}) and
Girshick et al.\ (\citeyear{Gir15-ICCV}), using pyramids of reference boxes
by Ren et al.\ (\citeyear{RenHeGirSun15-NIPS}), and using pyramids of feature maps
by Liu et al.\ (\citeyear{LiuAngErh16-ECCV}), 
Lin et al.\ (\citeyear{LinDolGirHeHarBel17-CVPR}), 
Wang et al.\ (\citeyear{WanZhaYuFenZha20-CVPR}),
Wang et al.\ (\citeyear{WanXieLiFanSon21-ICCV}) and
Fan et al.\ (\citeyear{FanXioManLi21-ICCV}).
Efficient multi-orientation detection methods for small objects have 
also been developed by Peng and Ge (\citeyear{PenGe26-FRS}).

\section{Background theory}

In this section, we introduce the notion of scale-space operations
based on spatial smoothing with rotationally symmetric Gaussian
kernels, and describe how directional derivatives based on this
isotropic scale-space concept relates to covariance under the
similarity group.

\subsection{Scale-normalised Gaussian directional derivative operators}

Scale-space theory provides a mathematical framework for 
representing image structures at multiple levels of detail. 
The scale-space representation
$L \colon \bbbr^2 \times \bbbr_+ \rightarrow \bbbr$
of a two-dimensional image $f \colon \bbbr^2 \rightarrow \bbbr$
is defined as the continuous one-parameter family 
of progressively smoothed images $L(\cdot;\; \sigma)$ obtained
by convolution
\begin{equation}
  \label{eq-scsp-def}
  L(\cdot;\; \sigma) = g(\cdot;\; \sigma) * f(\cdot).
\end{equation}
with Gaussian kernels
\begin{equation}
  g(x;\; \sigma) = \frac{1}{2 \pi \sigma^2} e^{-x^T x/2\sigma^2}
\end{equation}
of increasing scales $\sigma \in \bbbr_+$.

These Gaussian receptive fields constitute the unique smoothing kernels 
that satisfy a number of fundamental structural requirements, 
including linearity, shift invariance, a semi-group property over 
scale and non-enhancement of local extrema (simplification of
image structures from finer to coarser scales),
see Koenderink (\citeyear{Koe84-BC}),
Lindeberg (\citeyear{Lin96-ScSp}),
Weickert {\em et al.\/} (\citeyear{WeiIshImi99-JMIV})
and Lindeberg (\citeyear{Lin10-JMIV})
for formal proofs.

More generally, Gaussian derivative operators can be used as 
fundamental building blocks in both classical computer vision and 
deep convolutional networks. In the 2-D case,
with the image coordinates $x = (x_1, x_2)^T \in \bbbr^2$, the $m$th-order 
scale-normalised local directional derivative operators%
\footnote{Contrary to previous misunderstandings in the areas of
  image processing and computer vision, the mathematical definition 
  of the directional derivative operators in Equations~(\ref{eq-dir-phi-def})
  and~(\ref{eq-dir-orth-def}), leading to the steerability properties,
  is, however, not specific for the choice of combining these operators
  with a Gaussian smoothing kernel. The steerability of the directional
  derivative operator holds when applied to any
  continuously differentiable function.}
(for the scale-normalisation power $\gamma = 1$) in the 
preferred orientation of a receptive field $\varphi$ and orthogonal 
direction $\varphi^{\bot} = \varphi + \pi/2$ are
\begin{align}
  \begin{split}
    \label{eq-dir-phi-sc-norm-def}
    \partial_{\varphi,\norm}^{m} = s^{m/2}\partial_{\varphi}^{m},
  \end{split}\\
  \begin{split}
    \label{eq-dir-orth-sc-norm-def}    
    \partial_{\varphi^{\bot},\norm}^{m} = s^{m/2}\partial_{\varphi^{\bot}}^{m},
  \end{split}
\end{align}
where
\begin{align}
  \begin{split}
    \label{eq-dir-phi-def}
    \partial_{\varphi}^{m} = (e_{\varphi}^T \, \nabla_x)^m = 
    (\cos \varphi \, \partial_{x_1} + \sin \varphi \, \partial_{x_2})^{m},
  \end{split}\\
  \begin{split}
    \label{eq-dir-orth-def}    
    \partial_{\varphi^{\bot}}^{m} = (e_{\varphi^{\bot}}^T \, \nabla_x)^m =
    (- \sin \varphi \, \partial_{x_1} + \cos \varphi \, \partial_{x_2})^{m}.
  \end{split}
\end{align}

\noindent
Scale-normalised directional Gaussian derivative responses 
can then be computed as
(Lindeberg \citeyear{Lin97-IJCV})
\begin{multline}
  \label{eq-dir-der-2nd}
  L_{\varphi^{\alpha} (\varphi^{\bot})^{\beta},\norm}(x;\; \sigma) = \\
  = \partial _{\varphi^{\alpha} (\varphi^{\bot})^{\beta},\norm} L(x;\; \sigma) 
  = \sigma^{\alpha+\beta} \, \partial_{\varphi}^{\alpha} \, \partial_{\varphi^{\bot}}^{\beta} L(x;\; \sigma).
\end{multline}

\subsection{Spatial similarity groups}

The scale-rotation group in 2-D space is the
group of spatial similarity transformations parameterised
by the image transformations $A$ of the form 
\begin{equation}
    A = S_{x}R_{\theta} =
    S_{x} \left(
      \begin{array}{cc}
        \cos \theta & -\sin \theta \\
        \sin \theta & \cos \theta \\
      \end{array}
    \right),
\end{equation}
with a spatial scaling factor $S_x \in \bbbr_+$ and a rotation matrix 
$R_{\theta} \in SO(2)$, making $A$ a Lie subgroup of $GL(2,\bbbr)$.

Extending the group $A$ to include translations results in the direct similarity 
group $\operatorname{Sim}(2)$, which is an orientation-preserving 
subgroup of the general similarity group 
$\operatorname{Sim}^{+}(2) = \bbbr^2 \rtimes (O(2) \times \bbbr_+)$, 
where $\operatorname{Sim}^{+}(2)$ covers all similarity transformations: 
translations, scalings, rotations and reflections.
This makes $\operatorname{Sim}^{+}(2)$ a subgroup of the affine group 
$\operatorname{Aff}(2)$.

\subsection{Covariance properties of scale-space derivatives under geometric image transformations}

\subsubsection{Transformation property of scale-normalised derivatives
  under pure spatial scaling transformations}
\label{sec-transf-prop-sc-norm-ders-scaling}

Consider the spatial scale-space representation $L(x;\; \sigma)$ of
any 2-D image $f(x)$ according to (\ref{eq-scsp-def}).
Under a spatial scaling transformation
\begin{equation}
  f'(x) = f(x) \quad \mbox{for} \quad x' = S_x \, x,
\end{equation}
where $S_x >0$ is the spatial scaling factor,
regular scale-space derivatives
\begin{equation}
  \partial_{x^{\alpha}} L(x;\; \sigma)
  = \partial_{x_1^{\alpha_1} x_2^{\alpha_2}} L(x;\; \sigma)
\end{equation}
transform according to
\begin{equation}
  \label{eq-transf-ders-scaling}
  S_x^{|\alpha|} \, \partial_{x'^{\alpha}} L'(x';\; \sigma') = \partial_{x^{\alpha}} L(x;\; \sigma),
\end{equation}
where $L'$ denotes the scale-space representation of the transformed
image $f'$ according to $L(\cdot;\; \sigma') = g(\cdot;\; \sigma') * f'(\cdot)$
and with the transformed scale parameter $\sigma'$ defined according to
\begin{equation}
  \sigma' = S_x \, \sigma
\end{equation}
and $|\alpha| = \alpha_1 + \alpha_2$. With the introduction of
scale-normalised derivatives according to (Lindeberg \citeyear{Lin97-IJCV})
\begin{align}
  \begin{split}
    \partial_{x^{\alpha},\text{norm}} L(x;\; \sigma)
    & = \sigma^{|\alpha|} \, \partial_{x^{\alpha}} L(x;\; \sigma),
  \end{split}\\
  \begin{split}
    \partial_{x'^{\alpha},\text{norm}} L'(x';\; \sigma')
    & = \sigma'^{|\alpha|} \, \partial_{x'^{\alpha}} L'(x';\; \sigma'),
    \end{split}
\end{align}
the transformation property under scaling transformations
(\ref{eq-transf-ders-scaling}) reduces to the simpler form 
(Lindeberg \citeyear{Lin97-IJCV})
\begin{equation}
  \label{eq-transf-sc-norm-ders-scaling}
  \partial_{x'^{\alpha},\text{norm}} L'(x';\; \sigma')
  = \partial_{x^{\alpha},\text{norm}} L(x;\; \sigma).
\end{equation}

\subsubsection{Transformation property of directional derivatives
  under pure rotations}
\label{sec-transf-prop-dir-ders-rotation}

Correspondingly, under a pure spatial rotation
\begin{equation}
  f'(x') = f(x) \quad \mbox{for} \quad x' = R_{\theta} \, x,
\end{equation}
directional derivatives according to (\ref{eq-dir-phi-sc-norm-def}),
(\ref{eq-dir-orth-sc-norm-def}) and (\ref{eq-dir-phi-def}) of the
scale-space representations $L$ and $L'$ of the images
$f$ and $f'$, respectively, transform according to
\begin{equation}
  \label{eq-transf-prop-dir-ders-rotations}
  \partial_{\varphi'^{\alpha} (\varphi'^{\bot})^{\beta}} L'(x';\; \sigma')
  = \partial_{\varphi^{\alpha} (\varphi^{\bot})^{\beta}} L(x;\; \sigma)
\end{equation}
with the angles for the directional derivatives related according to
\begin{equation}
  \varphi' = \varphi+ \theta.
\end{equation}

\subsubsection{Transformation property of scale-normalised directional
  derivatives under joint scaling transformations and rotations}

By combining the above results in
Sections~\ref{sec-transf-prop-sc-norm-ders-scaling}
and~\ref{sec-transf-prop-dir-ders-rotation},
it follows that under a direct similarity transformation
\begin{equation}
  f'(x') = f(x) \quad \mbox{for} \quad x' = S_x \, R_{\theta} \, x,
\end{equation}
the scale-normalised directional derivatives of the
scale-space representations $L$ and $L'$ of the images
$f$ and $f'$, respectively, transform according to
\begin{equation}
  \partial_{\varphi'^{\alpha} (\varphi'^{\bot})^{\beta},\norm} L'(x';\; \sigma')
  = \partial_{\varphi^{\alpha} (\varphi^{\bot})^{\beta},\norm} L(x;\; \sigma).
\end{equation}
In this way, the scale-normalised directional derivatives of the
isotropic Gaussian scale-space representation are covariant under
similarity%
\footnote{Although we do not in this treatment explicitly consider
  reflections, due to the symmetry properties of the underlying
  convolution operation, the resulting representation will also be
  covariant under reflections. Thus, while we in this treatment only
  consider explicit image transformations in terms of direct
  similarity transformations, the resulting representation will be
  covariant under the more general similarity group.
  Since we want to have the ability of distinguishing between
  mirrorings of image data, the invariance property that we will aim
  at in this paper will only concern direct similarity
  transformations, and not the general similarity group.}
transformations, a basic property that we will then build
upon for constructing provably covariant deep networks under the
similarity group.

\section{Joint scale-orientation-invariant Gaussian derivative residual networks}

In this section, we introduce our extended GaussDerResNets,
based on receptive fields in terms of directional derivatives of
rotationally symmetric Gaussian kernel coupled in cascade, and
demonstrate how the resulting deep networks are covariant
under the similarity group as well as invariant under joint scaling
transformations and rotations.

\subsection{Jointly scale-orientation-covariant steerable Gaussian derivative layers and residual blocks}

The steerable Gaussian derivative layer over a 2-D spatial domain is constructed
out of scale-normalised Gaussian directional derivatives of
orders 1 and 2, with the corresponding convolution 
kernel defined as
\begin{multline}
  \label{eq-sc-rot-gauss-der-dir-layer}
  w(x;\; \sigma, \varphi) = \\
  \sum_{\substack{\alpha,\beta \geq 0 \\ 0 \leq \alpha + \beta \leq N}}
         m(\alpha, \beta) \, C_{\varphi^\alpha (\varphi^{\bot})^{\beta}}
          \, \sigma^{|\alpha+\beta|} \, \partial_{\varphi}^{\alpha} \, \partial_{\varphi^{\bot}}^{\beta} g(x;\; \sigma),
\end{multline}
with $m(\alpha, \beta)$ denoting the binomial coefficients
\begin{equation}
  m(\alpha, \beta) = \binom{\alpha + \beta}{\alpha}
\end{equation}
and the weights
$C_{\varphi^\alpha (\varphi^{\bot})^{\beta}} \in \bbbr$ are to be learned during training%
\footnote{This steerable Gaussian derivative layer definition can also be 
considered a computationally efficient special (separable) case of a more 
general layer constructed out of affine Gaussian derivative receptive fields. 
An affine layer would still include a parameter $\varphi$ to change the 
orientation of the receptive fields, and an additional anisotropy (elongation) 
in the form of a ratio between scale parameters $\sigma_{1}$ and $\sigma_{2}$ 
in two different directions. The level of anisotropy in each layer could be learned 
during training, providing more flexibility during optimisation.}.

Given the directional derivative of the Gaussian kernel according to
(\ref{eq-sc-rot-gauss-der-dir-layer}),
the operator ${\cal G}_{w,\sigma,\varphi}$, describing the effect of
a {\em steerable Gaussian derivative layer\/} at the scale $\sigma$ and
the orientation $\varphi$, can then be expressed as
\begin{align}
  \begin{split}
    (\mathcal{G}_{w,\sigma,\varphi} f)(x)
  \end{split}\nonumber\\
  \begin{split}
    = \relu
       \left(
         \left(
           \left(
             \vphantom{\frac{1}{2} C_{\varphi^{\bot} \varphi^{\bot}} \, \partial_{\varphi^{\bot} \varphi^{\bot},\norm}}
             C_0 + C_{\varphi} \, \partial_{\varphi,\norm}
             + C_{\varphi^{\bot}} \, \partial_{\varphi^{\bot},\norm} +
           \right.
         \right.
       \right.
  \end{split}\nonumber\\
  \begin{split}
     \left.
       \left.
         \left.
           \quad\quad            
           \frac{1}{2} C_{\varphi \varphi} \, \partial_{\varphi \varphi,\norm} +
           C_{\varphi \varphi^{\bot}} \, \partial_{\varphi\varphi^{\bot},\norm} +
         \right.
       \right.
     \right.
  \end{split}\nonumber\\
  \begin{split}
    \label{eq-sc-rot-gauss-der-layer-2D}    
    \left.
      \left.
        \left.
          \quad\quad            
          \frac{1}{2} C_{\varphi^{\bot} \varphi^{\bot}} \, \partial_{\varphi^{\bot} \varphi^{\bot},\norm}
        \right)
        g(\cdot;\; \sigma) * f(\cdot)
      \right)(x)\right),
  \end{split}
\end{align}
where the term $C_0$ can also be interpreted as corresponding to the bias term
before the non-linear activation function.
This can be written explicitly using 
Equations~(\ref{eq-dir-phi-sc-norm-def})--(\ref{eq-dir-orth-def}) and 
the double angle identities as
\begin{align}
  \begin{split}
    (\mathcal{G}_{w,\sigma,\varphi} f)(x) =
    \relu
    \left(
      \left(
        \left(
          \vphantom{C_{\varphi^{\bot} \varphi^{\bot}} \, (\sin^2 \varphi \, \partial_{xx} - \sin 2\varphi \, \partial_{xy} + \cos^2 \varphi \, \partial_{yy}) \Big( \Big)}
          C_{0} +
        \right.
      \right.
    \right.
  \end{split}\nonumber\\
  \begin{split}
    \left.
      \left.
        \left.
          \quad\quad
          \sigma \, \Big(C_{\varphi} \, (\cos \varphi \, \partial_{x} + \sin
          \varphi \, \partial_{y}) +
        \right.
      \right.
    \right.
  \end{split}\nonumber\\
  \begin{split}
    \left.
      \left.
        \left.
          \quad\quad
          C_{\varphi^{\bot}}(-\sin \varphi \, \partial_{x} + \cos \varphi \,  \partial_{y})\Big) + 
        \right.
      \right.
    \right.
  \end{split}\nonumber\\
  \begin{split}
    \left.
      \left.
        \left.
          \quad\quad
          \frac{\sigma^{2}}{2} \, \Big(C_{\varphi \varphi} \, (\cos^2 \varphi \, \partial_{xx} + \sin 2\varphi \, \partial_{xy} + \sin^2 \varphi \, \partial_{yy}) +
        \right.
      \right.
    \right.
  \end{split}\nonumber\\
  \begin{split}
    \left.
      \left.
        \left.
          \quad\quad
          C_{\varphi \varphi^{\bot}} \, (-\sin 2\varphi \, \partial_{xx} + 2\cos 2\varphi \, \partial_{xy} + \sin 2\varphi \, \partial_{yy}) +
        \right.
      \right.
    \right.
  \end{split}\nonumber\\
  \begin{split}
    \left.
      \left.
        \left.
          \quad\quad
          C_{\varphi^{\bot} \varphi^{\bot}} \, (\sin^2 \varphi \,
          \partial_{xx} - \sin 2\varphi \, \partial_{xy} + \cos^2
          \varphi \, \partial_{yy})
          \vphantom{C_{\varphi^{\bot} \varphi^{\bot}}^2}
        \right)
        \times
      \right.
    \right.
  \end{split}\nonumber\\
  \begin{split}
    \label{eq-sc-rot-gauss-der-layer-2D-explicit}
    \left.
      \left.
        \quad\quad
       g(\cdot;\; \sigma) * f(\cdot)
        \vphantom{C_{\varphi^{\bot} \varphi^{\bot}} \, (\sin^2 \varphi \, \partial_{xx} - \sin 2\varphi \, \partial_{xy} + \cos^2 \varphi \, \partial_{yy}) \Big( \Big)}
      \right)(x)\right).
  \end{split}
\end{align}
Then, the {\em steerable Gaussian derivative residual block\/} is constructed out 
of two such provably scale-orientation-covariant steerable Gaussian
derivative layers coupled in cascade, with complementary batch normalisation
(BN) stages and pointwise (non-linear) activation functions in-between,
together with a skip connection, thereby leading to the following definition:
\begin{multline}
  \label{eq:directional-gaussres-block}
  ({\cal M}_{w_1,w_2,\sigma, \varphi} f)(x) = \relu( f(x) + \\
  \operatorname{BN}((w_2(\cdot;\; \sigma, \varphi) * \relu(\operatorname{BN}((w_1(\cdot;\; \sigma, \varphi) * f(\cdot)))))(x))).
\end{multline}
The activation functions could either be the standard ReLU function, or the 
modern GeLU, SiLU or Swish, which have been shown to lead to increased
training stability in other types of deep networks.%
\footnote{In this paper, we consider only ReLU activations and
  the ResNet v1 architecture. In our initial tests, we have not found
  any benefits from using more modern activation functions or the
  ResNet v2 architecture based on pre-activation residual blocks.}

\subsection{Multi-scale-orientation-channel steerable GaussDerResNet architecture}

\subsubsection{Single-scale-channel networks}
\label{sec-single-sc-chan-network}

Given (i)~an input image $f \colon \bbbr^2 \rightarrow \bbbr$,
(ii)~a fixed value of the initial scale level $\sigma_0 \in \bbbr_+$
and (iii)~a set of uniformly distributed orientations $\varphi_j$
on the circle according to $\varphi_j = (j -1) \, \Delta \varphi$
for $j \in J = [1, |J|]$ and $\Delta \varphi = 2\pi/[J|$,
we can define a single-scale-multi-orientation-channel network,
based on
directional Gaussian derivatives over multiple orientations,
by combining the following types of operations
between the levels, as indexed by $k \in [1, K]$:
\begin{itemize}
\item
  {\bf The first layer:} for $k = 1$ a first steerable Gaussian
  derivative layer of the form (\ref{eq-sc-rot-gauss-der-layer-2D})
  with a complementary batch normalisation stage:
  \begin{equation}
    \label{eq-first-layer-single-scale-network}
    F_{\sigma_0,\varphi_j,1} = {\cal G}_{w_1,\sigma_1,\varphi_j}(f).
  \end{equation}
\item
  {\bf The intermediate layers:} for $k \in [2, K-1]$ a set of following
  steerable Gaussian derivative residual blocks of the form
  (\ref{eq:directional-gaussres-block}) coupled in cascade:
  \begin{equation}
    \label{eq-intermed-layer-single-scale-network}    
    F_{\sigma_0,\varphi_j,k} = 
    {\cal M}_{w_{2k-2},w_{2k-1},\sigma_k,\varphi_j}(F_{\sigma_0,\varphi_j,k-1}).
  \end{equation}
\item
  {\bf The final layer:} for $k = K$ a final steerable Gaussian
  derivative layer of the form (\ref{eq-sc-rot-gauss-der-layer-2D})
  with a complementary batch normalisation stage:
  \begin{equation}
    \label{eq-final-layer-single-scale-network}    
    F_{\sigma_0,\varphi_j,K}(\cdot) =
    {\cal G}_{w_{2K-2},\sigma_K,\varphi_j}(F_{\sigma_0,\varphi_j,K-1}).
  \end{equation}
\item
  {\bf A pointwise orientation pooling step:}
  to obtain an orientation-invariant response, we select the strongest
  response over all the orientation channels:
  \begin{multline}
    F_{\sigma_0,K}(x)
    = \operatorname{OriPool}_{j \in J}(F_{\sigma_0,\varphi_j,K}(\cdot))(x) = \\
    = \max_{j \in J} F_{\sigma_0,\varphi_j,K}(x).
  \end{multline}
\item
  {\bf A global spatial max pooling step:}
  to make the response invariant to local spatial translations of the (single)
  object to be recognised, we select the maximum response over
  the image domain:
  \begin{equation}
   \Gamma_{\sigma_{0}} (f)
    = \operatorname{SpatPool}(F_{\sigma_0,K}) 
    = \sup_{x \in \bbbr^2} F_{\sigma_0,K}(x).
  \end{equation}
\end{itemize}
By, in addition, extending the final layer over the set of classes $c$,
we can construct a single-scale-channel network of the form
\begin{equation}
  \label{fig-single-chan-gaussderresnet-architecture}
  \Gamma^c_{\sigma_{0}} (f)
  = \operatorname{SpatPool}(\operatorname{OriPool}_{j \in J}(\Lambda^c_{\sigma_{0},\varphi_j}(f))),
\end{equation}
where the operator $\Lambda^c_{\sigma_{0},\varphi_j}$ in
\begin{equation}
  \label{eq-def-final-layer-from-lambda}
  F^c_{\sigma_0,\varphi_j,K} = \Lambda^c_{\sigma_{0},\varphi_j}(f)
\end{equation}
defines
a {\em pure single-scale-orientation channel\/} for the class $c$
for the initial scale level $\sigma_0$ and the orientation $\varphi_j$,
without any orientation or spatial pooling stages. We refer to such 
multi-orientation-channel networks as RotGaussDerResNets.

In this cascade of steerable Gaussian derivative layers and residual
blocks, the scale parameter $\sigma_k$ at each level
$k \geq 1$ increases according to a geometric progression
\begin{equation}
  \label{eq-incr-scales-later-stages-single-sc-chann-network}
  \sigma_k = \sigma_0 \, r^{k-1}
\end{equation}
for some suitably chosen scale ratio $r > 1$.

This choice is motivated by the requirement of self-similarity across
scales, and has also been demonstrated to work very well in practice
in previous studies of Gaussian derivative networks
(Lindeberg \citeyear{Lin22-JMIV},
Perzanow\-ski and Lindeberg \citeyear{PerLin25-JMIV,PerLin26-JMIV}).
Specifically, it has been demonstrated in
Perzanowski and Lindeberg (\citeyear{PerLin25-JMIV}),
that the additional flexibility obtained by instead learning the scale
levels only leads to a marginal increase in the accuracy of the network.
For these reasons, throughout this work we will make use of a
logarithmic distribution of the scale levels according to
(\ref{eq-incr-scales-later-stages-single-sc-chann-network}).

\begin{figure}[hbtp]
  \begin{center}
    \begin{tabular}{c}
       \includegraphics[width=0.46\textwidth]{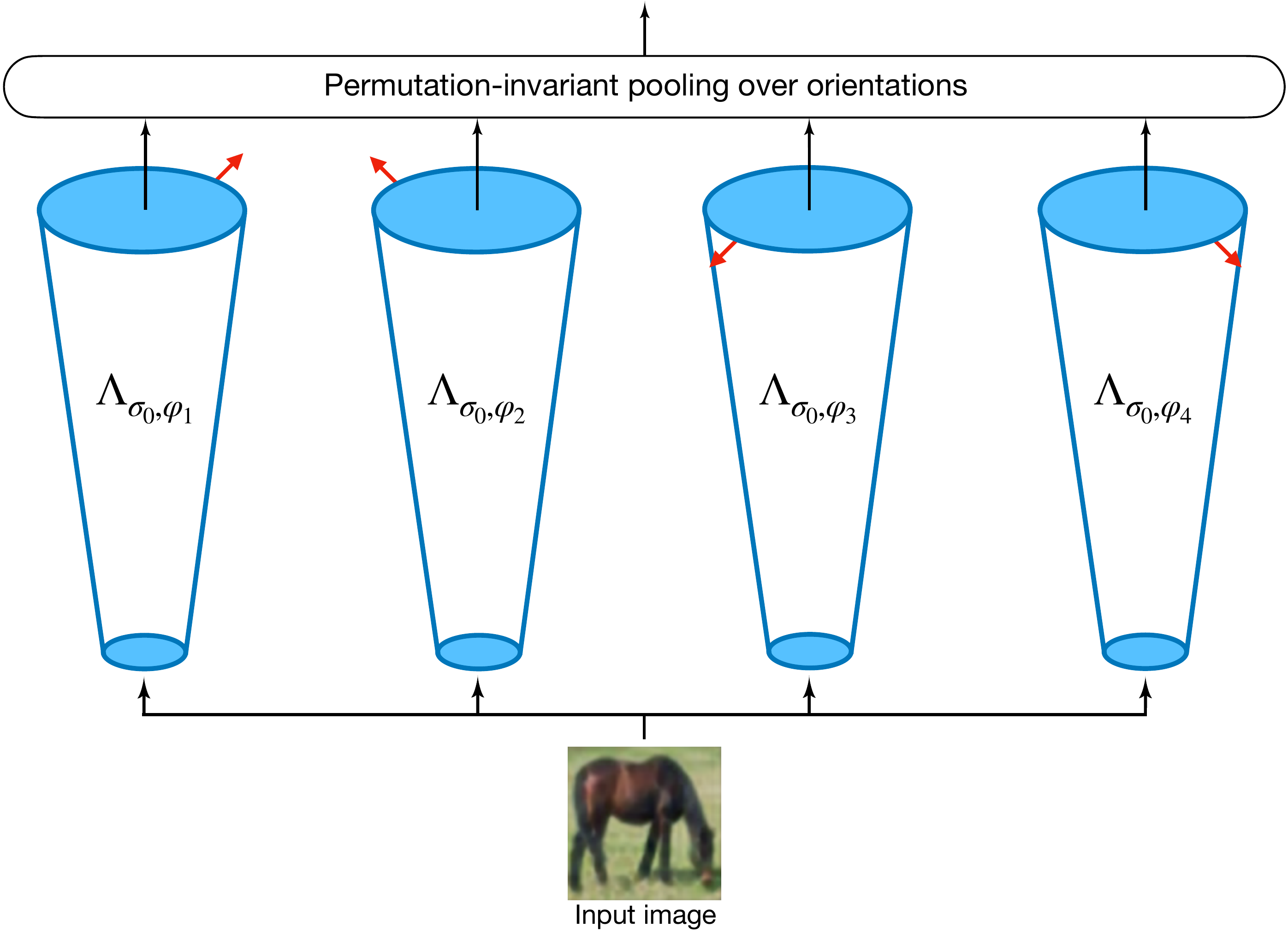}
    \end{tabular}
  \end{center}
\caption{Conceptual illustration of a sideways view of a discretised 
  multi-orientation-channel GaussDerResNet, constructed out of 
  4 parallel orientation-channels, for 4 different 
  preferred orientations $\varphi_{j}$, with each red arrow indicating the
  preferred orientation of the corresponding orientation channel.
  From a theoretical viewpoint, depicting the orientation-channels as 
  placed in a circular manner would be more appropriate, due to the periodic 
  nature of the orientations (see Figure~\ref{fig-discrete-net-diagrams-main}(b)).
  Here, instead, these representations are all flattened out into a single
  row in the illustration. 
  This design is analogous to the multi-scale-channel 
  GaussDerResNets (see Figure~4 in Perzanowski and Lindeberg 
  (\citeyear{PerLin26-JMIV})), with the main differences being that
  (i)~each orientation-channel has a different orientation $\varphi_{j}$ 
  (uniformly spaced by $\Delta \varphi$), 
  (ii)~each orientation-channel is based on the same initial scale
  $\sigma_{0}$, making this a single-scale-channel architecture, 
  with pooling performed over these orientation channels (and not 
  along the scale dimension), and
  (iii)~there is no spatial selection stage before pooling.
  The filters in the orientation channels are rotated copies of each other, 
  and all share the same weights, similar to how in multi-scale-channel 
  GaussDerResNets the filters in all the scale-channels are parallel 
  rescaled copies of each other. The scales of the receptive fields in the 
  first and the final layers of each orientation-channel are depicted as blue 
  circles with their radii proportional to their scales $\sigma_{k}$, and with 
  their size increasing with depth according to 
  Equation~(\ref{eq-incr-scales-later-stages-single-sc-chann-network}). 
  The entire convolutional stages $\Lambda_{\sigma_{0}, \varphi_{j}}$ 
  form the tapered cylinders. For this architecture to produce a classification 
  decision, the output from the pooling stage would be passed on to a 
  spatial selection stage, and the final prediction computed using $\argmax()$. 
  This entire structure is rotation invariant.}
\label{fig-rotgaussder-full-diagram-main}
\end{figure}

\subsubsection{Multi-scale-channel networks}
\label{sec-multi-sc-chan-network}

By, in addition, extending the above definition over multiple values of the
initial scale parameter $\sigma_{i,0}$,
we can construct a {\em multi-scale-channel network\/}
for image classification/single object recognition
over the class indices $c$ according to
\begin{multline}
   \label{eq:max-pooling-over-scale-rot}
   \text{logits}^{c}(f) =
   \operatorname{ScalePool}_{i\in I}(\Gamma_{\sigma_{i,0}}^{c}(f)) = \\
   = \operatorname{ScalePool}_{i\in
     I}(\operatorname{SpatPool}(\operatorname{OriPool}_{j \in J}(\Lambda^c_{\sigma_{i,0},\varphi_j}(f)))),
\end{multline}
where
\begin{itemize}
\item
  the operator $\operatorname{ScalePool}_{i\in I}$ 
  denotes the scale pooling mechanism in
  terms of either max pooling 
  \begin{multline}
    \label{eq:max-pooling-over-scales}
    \operatorname{ScalePool}_{\maximum}(\{ \Gamma_{\sigma_{i,0}}^{c}(f) \}_{i=1}^{|I|}) = \\
    = \sup_{i \in I} \operatorname{SpatSel}(\Lambda_{\sigma_{i,0}}^{c}(f)),
  \end{multline}
  or logsumexp pooling 
  \begin{multline}
    \label{eq:logsumexp-pooling-over-scales}
    \operatorname{ScaleSel}_{\logsumexp}(\{ \Gamma_{\sigma_{i,0}}^{c}(f) \}_{i=1}^{|I|}) = \\
    = \log{\sum_{i \in I} \exp\left(\Gamma_{\sigma_{i,0}}^{c}(f)\right)}
  \end{multline}
  over the set of scale channels $I$.
\end{itemize}
The resulting multi-scale-and-orientation-channel GaussDerResNet, 
which we abbreviate as SimGaussDerResNet, due to its ability to handle 
similarity transformations, is intended to handle tasks similar to
image classification or single-object detection and recognition,
over variabilities in the scale and the orientation of the
underlying image structures.

\begin{figure*}[hbtp]
  \begin{center}
    \begin{subfigure}{0.32\textwidth}
        \centering
        \raisebox{1cm}{\includegraphics[width=\linewidth]{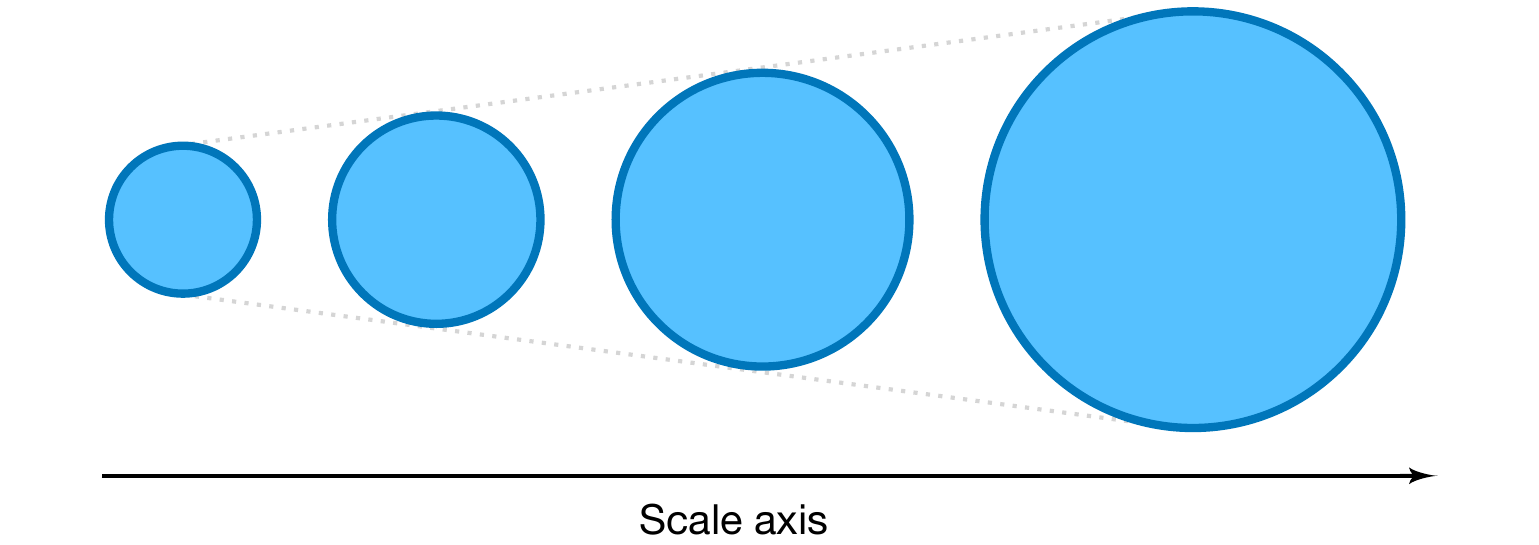}}
        \caption{A 2D diagram of a discrete multi-scale-channel GaussDerResNet, consisting of 4 scale channels}
        \label{fig:subfig-disc-multi-scale-diag-main}
    \end{subfigure}
    \hfill
    \begin{subfigure}{0.2\textwidth}
        \centering
        \includegraphics[width=\linewidth]{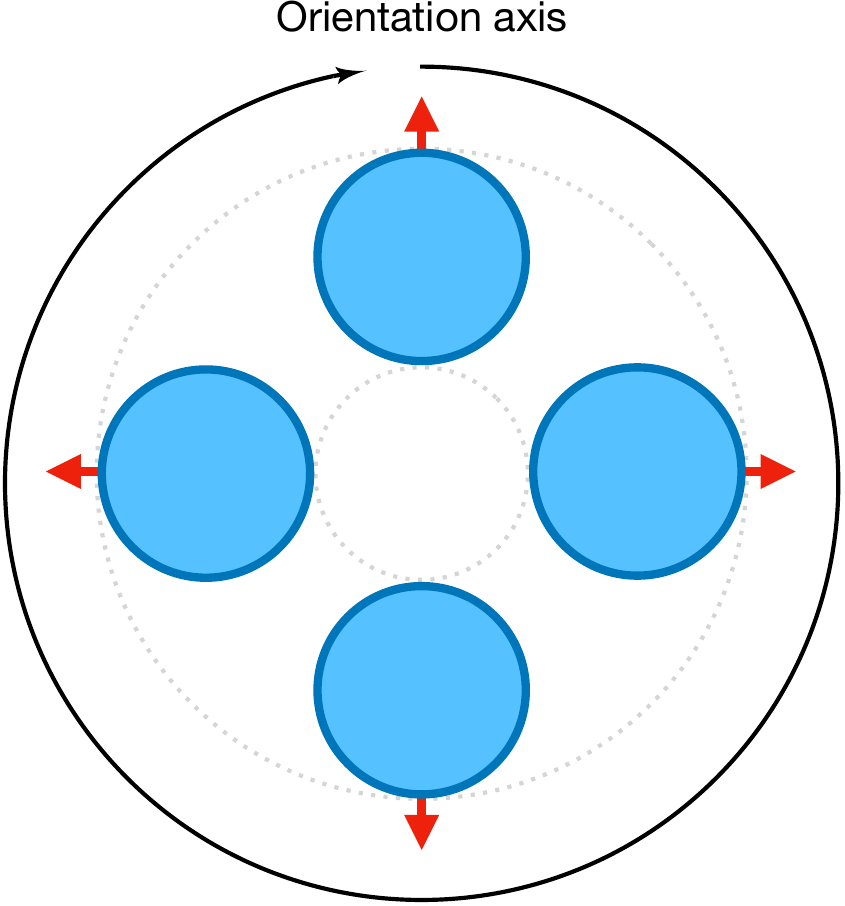}
        \caption{A 2D diagram of a discrete multi-orientation-channel GaussDerResNet, consisting of 4 perpendicular orientation channels}
        \label{fig:subfig-disc-multi-orient-diag-main}
    \end{subfigure}
    \hfill
    \begin{subfigure}{0.32\textwidth}
        \centering
        \includegraphics[width=\linewidth]{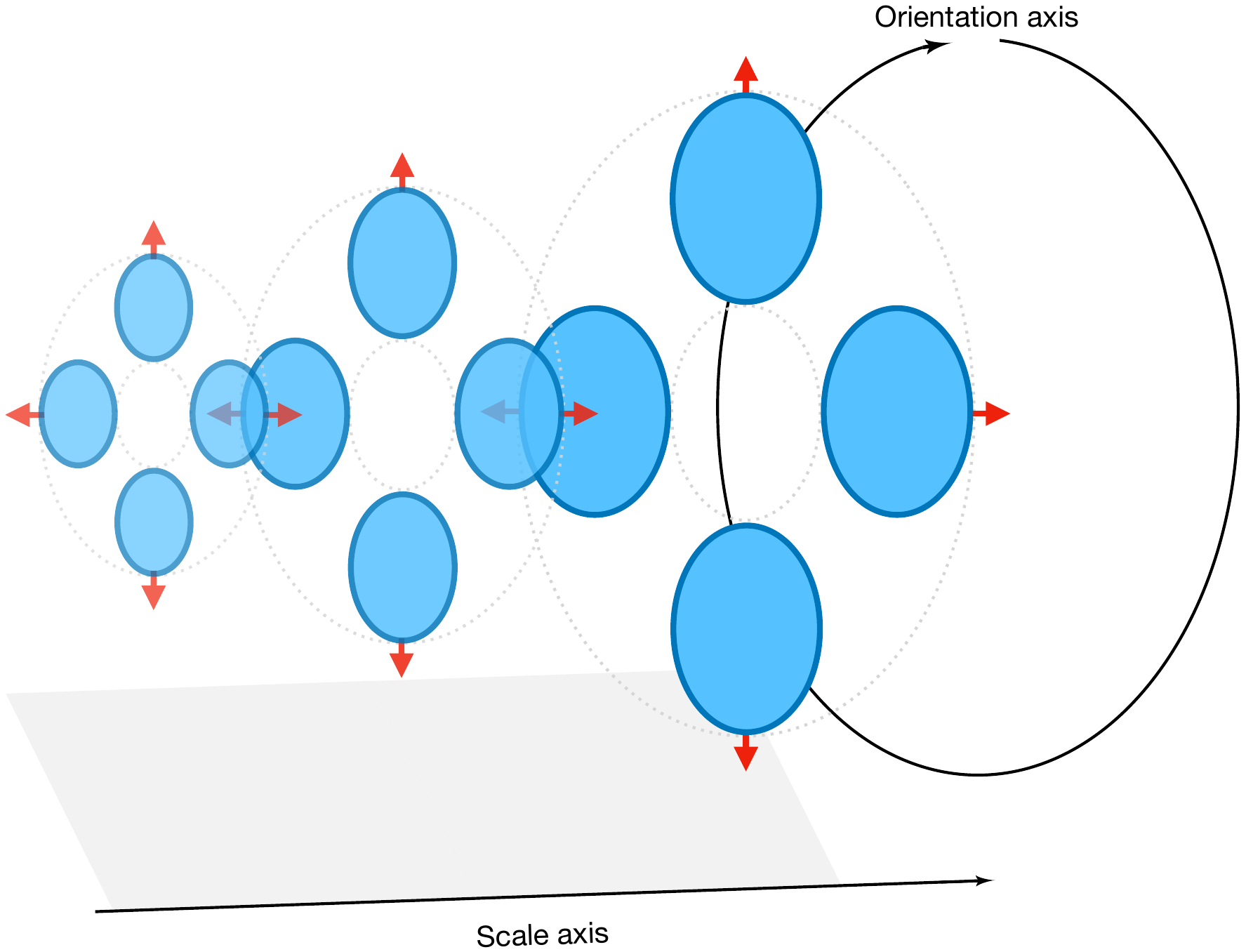}
        \caption{A 3D diagram of a sideways view of a discrete SimGaussDerResNet, consisting of 3 scale channels and 4 perpendicular orientation channels}
        \label{fig:subfig-disc-joint-scale-orient-diag-main}
    \end{subfigure}
  \end{center}
  \caption{Schematic representations of the discretised (a)~multi-scale-channel, 
  (b)~multi-orientation-channel and (c)~multi-scale-and-orientation-channel 
  GaussDerResNets. The scale-channels of the network are here depicted as 
  blue circles, with the radius of each circle representing the scale
  of the receptive field of the final layer of each scale-channel,
  which in turn is proportional to the initial scale level
  $\sigma_{0,i}$ for the same scale channel.
  The red arrows in subfigure~(b) represent the preferred orientations
  of the orientation-channels at the current scale level.
  These diagrams are simplified in the sense that
  the circles provide a bird's-eye view over the tops of the channels, 
  meaning that the height/depth of the network is not explicitly
  depicted here, only 
  the final effective receptive field (see Figure~\ref{fig-rotgaussder-full-diagram-main} 
  for a more accurate sideways representation of a multi-orientation-channel 
  GaussDerResNet).
  In practice, 
  the output of the final convolutional layer in the network in subfigure~(c) 
  is parameterised over the dimensions of [scale, orientation, number of classes, 
  image width, image height]. In subfigure~(a), the preferred orientations of 
  the scale-channels have not been depicted. Pooling over the
  orientations, followed by spatial selection and pooling across all
  the scales, is performed before the classification prediction is made (not depicted here).}
  \label{fig-discrete-net-diagrams-main}
  
  \begin{center}
    \begin{subfigure}[t]{0.32\textwidth}
        \centering
        \raisebox{0.5cm}{\includegraphics[width=\linewidth]{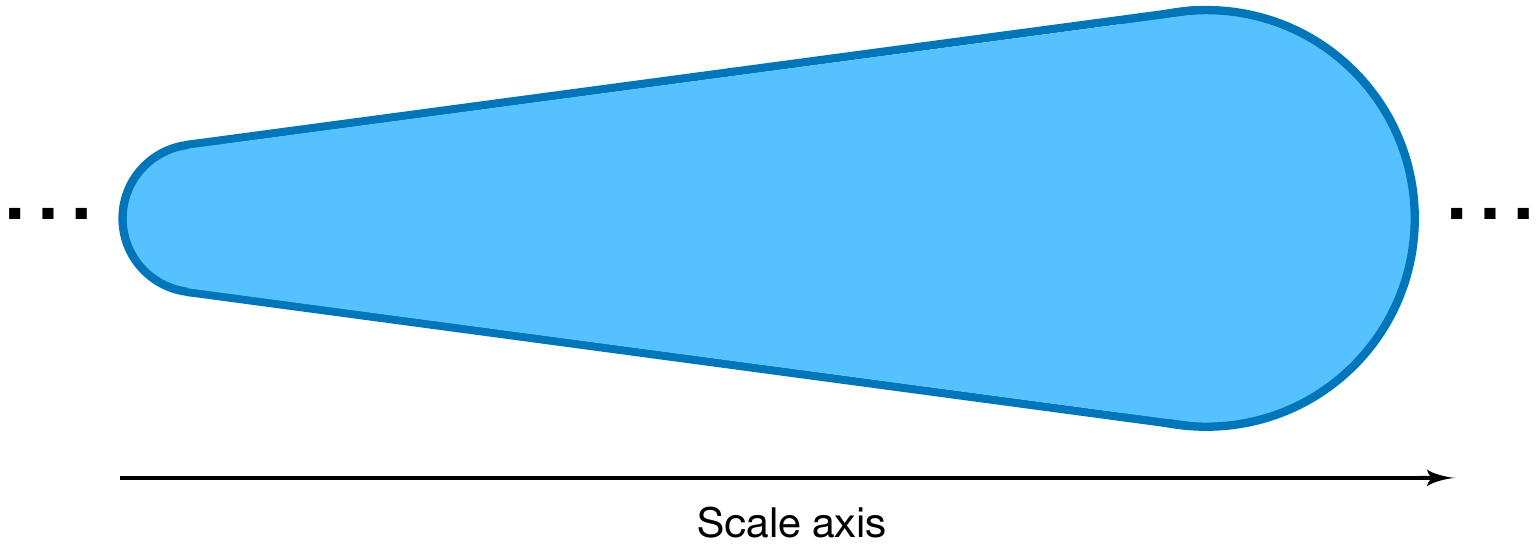}}
        \caption{A 2D diagram of a continuous multi-scale-channel GaussDerResNet}
        \label{fig:subfig-cont-multi-scale-diag-main}
    \end{subfigure}
    \hfill
    \begin{subfigure}[t]{0.2\textwidth}
        \centering
        \includegraphics[width=\linewidth]{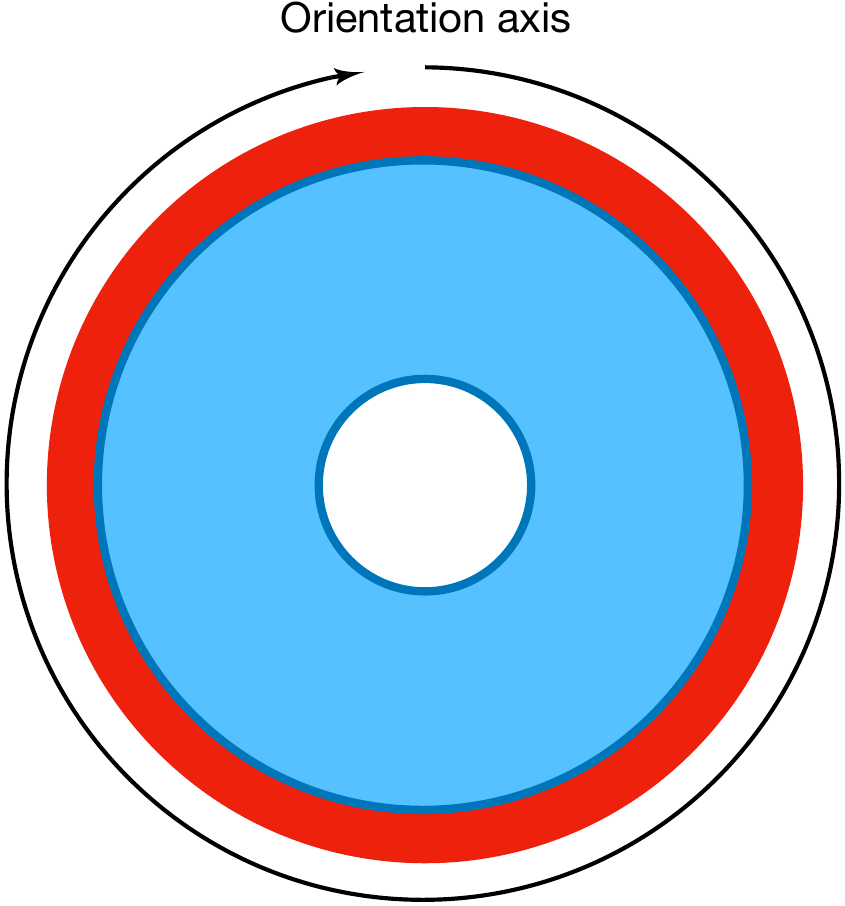}
        \caption{A 2D diagram of a continuous multi-orientation-channel GaussDerResNet}
        \label{fig:subfig-cont-multi-orient-diag-main}
    \end{subfigure}
    \hfill
    \begin{subfigure}[t]{0.32\textwidth}
        \centering
        \includegraphics[width=\linewidth]{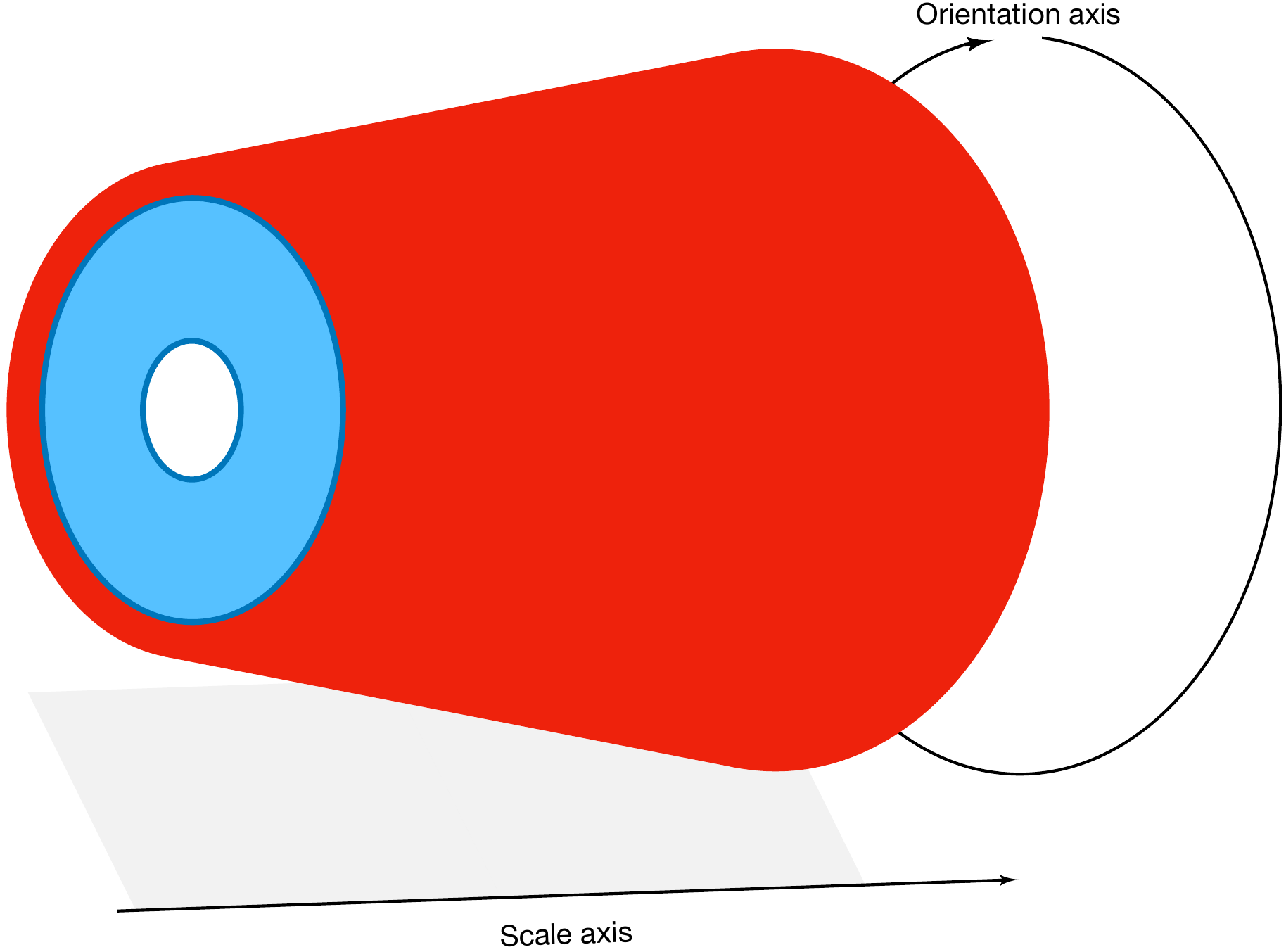}
        \caption{A 3D diagram of a sideways view of the continuous SimGaussDerResNet, showing its cross-section at a certain scale}
        \label{fig:subfig-cont-joint-scale-orient-diag-main}
    \end{subfigure}
  \end{center}
  \caption{Schematic representations of the corresponding continuous 
  (a)~multi-scale-channel, (b)~multi-orientation-channel and (c)~multi-scale-and-orientation-channel 
  GaussDerResNets. The subfigures constitute continuous analogues of the 
  diagrams in Figure~\ref{fig-discrete-net-diagrams-main}, where, instead of 
  consisting of a finite number of scale channels for a discrete
  implementation, here instead consist of a continuum of scale channels.
  The red band along the edge of each channel does, in turn, represent how
  every possible orientation is represented by a continuum of
  orientation channels.
  Again, these illustrations are simplified with only the top layer of each channel visible, 
  meaning that the displayed multi-channel networks are 2D representations 
  of 3D networks, while the SimGaussDerResNet diagram is a 3D representation 
  of a 4D architecture, projected down to 2D.}
  \label{fig-continuous-net-diagrams-main}
\end{figure*}

\subsubsection{Distribution of the scale levels}

In this setting,  the different scale channels are copies of each
other, while at different scales,
with the initial scale parameters $\sigma_{i,0}$ in the different scale
channels, as indexed by $i \in I$, related according to
\begin{equation}
  \sigma_{i,0} = \lambda^{i-1} \sigma_{1,0},
\end{equation}
where we typically take the scale ratio $\lambda$ between adjacent
scale channels as $\lambda = \sqrt{2}$, based on earlier successful
applications of using this value in Gaussian derivative networks
without extensions to rotational covariance
(Lindeberg \citeyear{Lin22-JMIV},
Perzanowski and Lindeberg \citeyear{PerLin25-JMIV,PerLin26-JMIV}).
See also Jansson and Lindeberg (\citeyear{JanLin22-JMIV}) for an 
experimental determination of suitable values for this parameter
for another closely related approach for multi-scale-channel networks,
based on applying the same deep network to a set of rescaled copies of
the input image, as opposed to the approach considered here, of
applying a set of rescaled filters to the same input image.

Thus, when further combining the use of different initial scale values
for different scale channels with increasing scale values according to
(\ref{eq-incr-scales-later-stages-single-sc-chann-network}) towards
higher values in higher layers in the hierarchy for 
any scale channel, we obtain that the scale
value at the level $k \in [1, K]$ in the scale channel with
the index $i \in [1, |I|]$ is given by
\begin{equation}
  \sigma_{i,k} = \sigma_0 \, \lambda^{i-1}  \, r^{k-1}.
\end{equation}

\subsection{Covariance and invariance properties under the similarity
  group for multi-scale-orientation-channel Gaussian derivative
  residual networks}

In this section, we will derive the covariance properties under the full
similarity group for the proposed class of SimGaussDerResNets,
by showing that the multiple scale-orientation-channels 
within this architecture commute with the action of the general 
similarity group $\operatorname{Sim}^{+}(2)$.

With the use of permutation-invariant pooling operations over the 
combined scale- and orientation channels in the networks, we will
additionally show that this architecture can further be made provably 
invariant with respect to the group $\operatorname{Sim}(2)$ of 
direct similarity transformations, that is excluding reflections.

Standard convolutional neural networks typically learn to handle scaling 
or rotation transformations directly from data during training, with that ability 
encoded in the network weights in a manner that may not be easily uncovered. 
The SimGaussDerResNets hard-code the ability to handle these symmetry 
transformations in a theoretically well-defined manner, thereby making the 
processing more interpretable, and also opening up for the deep network to
generalise to image orientations and scales that are not spanned by
the training data.

\subsubsection{Scale covariance of steerable Gaussian derivative
  layers and steerable Gaussian derivative residual blocks}

In Lindeberg (\citeyear{Lin22-JMIV}) and
Perzanowski and Lindeberg (\citeyear{PerLin26-JMIV}),
we have shown that a regular Gaussian derivative layer
based on partial derivatives of the Gaussian kernel is scale covariant

The steerable Gaussian derivative layer, defined from directional
derivatives of the Gaussian kernel according to
(\ref{eq-sc-rot-gauss-der-layer-2D}), corresponds to the computation
of polynomial combinations of partial derivatives of the Gaussian
kernel, where the coefficients are monomials in terms of powers of
$\cos \varphi$ and $\sin \varphi$.

Therefore, the scale-covariant properties
(\ref{eq-transf-sc-norm-ders-scaling}) of partial derivatives of
Gaussian kernels carry over to directional derivatives
(\ref{eq-transf-prop-dir-ders-rotations}) of the Gaussian
kernel, which thereby imply that the steerable Gaussian derivative
layer according to (\ref{eq-sc-rot-gauss-der-layer-2D}) is scale
covariant.

Let $f \colon \bbbr^2 \rightarrow \bbbr$ and
$f' \colon \bbbr^2 \rightarrow \bbbr$
be two functions that are related according to a scaling
transformation of the form
\begin{equation}
  f'(x') = f(x) \quad\quad \mbox{for $x' = S_x \, x$},
\end{equation}
where $S_x \in \bbbr_+$ is the spatial scaling factor.
Then, the representations $G_{\sigma,\varphi}(x)$ and
$G'_{\sigma',\varphi}(x')$ obtained by applying the
steerable Gaussian derivative operator
$\mathcal{G}_{w,\sigma,\varphi}$
according to (\ref{eq-sc-rot-gauss-der-layer-2D})
to $f$ and $f'$, respectively,
\begin{align}
  \begin{split}
    G_{\sigma,\varphi} = \mathcal{G}_{w,\sigma,\varphi} \, f,
  \end{split}\\
  \begin{split}
    G'_{\sigma',\varphi} = \mathcal{G}_{w,\sigma',\varphi} \, f'.
  \end{split}
\end{align}
are related according to
\begin{equation}
  G'_{\sigma',\varphi}(x') = G_{\sigma,\varphi}(x),
\end{equation}
provided that the respective scale parameters $\sigma$ and $\sigma'$ are related
according to
\begin{equation}
  \label{eq-match-scales-sc-cov}
  \sigma' = S_x \, \sigma.
\end{equation}
The steerable Gaussian derivative residual block according to
(\ref{eq:directional-gaussres-block}) is, in turn, constructed by coupling
two such Gaussian derivative layers in cascade, with non-linearities in
between. The scale covariance properties are not affected by the
addition of a skip connection, since the transfer of information
by the skip connection is also scale covariant.
In addition, the scale-covariant properties are not
affected by the pointwise non-linearities or the batch normalisation
step, thereby implying that also the steerable Gaussian derivative
block is scale covariant.

Thus, the representations obtained by applying the
steerable Gaussian derivative residual block operator
${\cal M}_{w_1,w_2,\sigma, \varphi}$ according to
(\ref{eq:directional-gaussres-block}) to
$f$ and $f'$, respectively,
\begin{align}
  \begin{split}
    M_{\sigma,\varphi} = {\cal M}_{w_1,w_2,\sigma,\varphi} \, f,
  \end{split}\\
  \begin{split}
    M'_{\sigma',\varphi} = {\cal M}_{w_1,w_2,\sigma',\varphi} \, f',
  \end{split}
\end{align}
are also related according to
\begin{equation}
  M'_{\sigma',\varphi}(x') = M_{\sigma,\varphi}(x),
\end{equation}
provided that the respective scale parameters $\sigma$ and $\sigma'$ are related
according to (\ref{eq-match-scales-sc-cov}).

\subsubsection{Rotation covariance of steerable Gaussian derivative
  layers and steerable Gaussian derivative residual blocks}

The directional derivatives of the Gaussian kernel transform according
to (\ref{eq-transf-prop-dir-ders-rotations}) under rotations.
This implies that the steerable Gaussian derivative layer
according to (\ref{eq-sc-rot-gauss-der-layer-2D})
is also rotationally covariant.

Let $f \colon \bbbr^2 \rightarrow \bbbr$ and
$f' \colon \bbbr^2 \rightarrow \bbbr$
be two functions that are related according to a rotation
of the form
\begin{equation}
  f'(x') = f(x) \quad\quad \mbox{for $x' = R_{\theta} \, x$},
\end{equation}
where $\theta \in [0, 2\pi[$ is the rotation angle.
Then, the representations $G_{\sigma,\varphi}(x)$ and
$G'_{\sigma,\varphi'}(x')$ obtained by applying the
steerable Gaussian derivative operator
$\mathcal{G}_{w,\sigma,\varphi}$
according to (\ref{eq-sc-rot-gauss-der-layer-2D})
to $f$ and $f'$, respectively,
\begin{align}
  \begin{split}
    G_{\sigma,\varphi} = \mathcal{G}_{w,\sigma,\varphi} \, f,
  \end{split}\\
  \begin{split}
    G'_{\sigma,\varphi'} = \mathcal{G}_{w,\sigma,\varphi'} \, f'.
  \end{split}
\end{align}
are related according to
\begin{equation}
  G'_{\sigma,\varphi'}(x')  = G_{\sigma,\varphi}(x),
\end{equation}
provided that the respective orientations $\varphi$ and $\varphi'$ are related
according to
\begin{equation}
  \label{eq-transf-prop-ori-rotation-covariance}
  \varphi' = \varphi + \theta.
\end{equation}
Again, since the steerable Gaussian derivative residual block
is constructed by coupling two steerable Gaussian derivative layers in
cascade, with non-linearities in between as well as an added skip
connection and complementary batch normalisation stages that do not affect the
rotation covariance properties, it follows that also the steerable Gaussian
derivative residual blocks are rotation covariant.

Thus, the representations obtained by applying the
steerable Gaussian derivative residual block operator
${\cal M}_{w_1,w_2,\sigma, \varphi}$ according to
(\ref{eq:directional-gaussres-block}) to
$f$ and $f'$, respectively,
\begin{align}
  \begin{split}
    M_{\sigma,\varphi} = {\cal M}_{w_1,w_2,\sigma,\varphi} \, f,
  \end{split}\\
  \begin{split}
    M'_{\sigma,\varphi'} = {\cal M}_{w_1,w_2,\sigma,\varphi'} \, f',
  \end{split}
\end{align}
are also related according to
\begin{equation}
  M'_{\sigma,\varphi'}(x') = M_{\sigma,\varphi}(x) 
\end{equation}
provided that the respective orientations $\varphi$ and $\varphi'$ are related
according to (\ref{eq-transf-prop-ori-rotation-covariance}).

\subsubsection{Covariance properties of the proposed
  multi-scale-orientation-channel networks under similarity transformations}

By coupling a set of scale-covariant and rotation-covariant
operations in cascade, it follows that the composed operations
will also be covariant under scaling transformations and rotations.
Thereby, the entire single-scale-channel networks defined in
Section~\ref{sec-single-sc-chan-network} will be jointly
scale and rotation covariant.

\begin{figure}[ht]
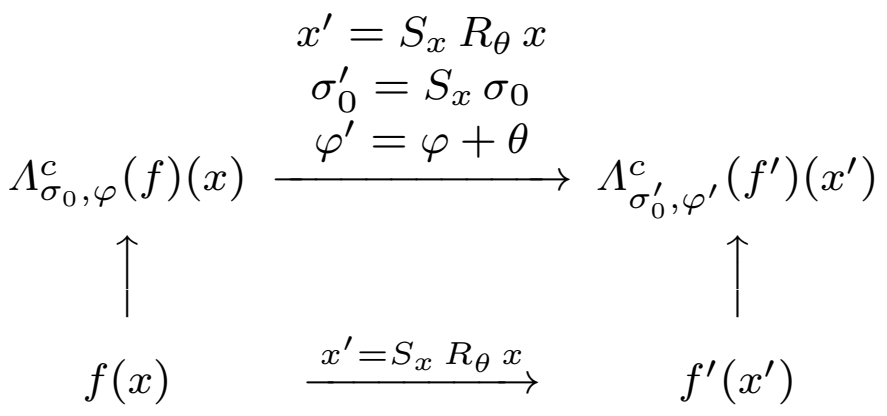

  \begin{center}
    \[
      \hspace{14mm}\begin{CD}
        \Lambda^c_{\sigma_{0},\varphi}(f)(x) @>{\begin{array}{c}x' = S_x \,
          R_{\theta} \, x \\ \sigma'_{0} = S_x \, \sigma_{0} \\
                                                      \varphi' =
                                                      \varphi + \theta
                                                      \end{array}}>> \Lambda^c_{\sigma'_{0},\varphi'}(f')(x')\\     
        @AA{}A @AA{}A \\
        f(x) @>{x' = S_x \, R_{\theta} \, x}>> f'(x')
      \end{CD}
    \]
  \end{center}
    \caption{Commutative diagram for the combined scale and
      orientation channels $\Lambda^c_{\sigma_{0},\varphi}(f)(x)$ in
      the similarity-covariant SimGaussDerResNet architecture
      under similarity transformations of the form
      $x' = S_x \, R_{\theta} \, x$, with $S_x$ denoting a spatial
      scaling factor and $R_{\theta}$ a rotation matrix.
      The combined scale and orientation channels are equal,
      such that the scale-orientation channels $\Lambda^c_{\sigma'_{0},\varphi'}(f')(x')$ 
      computed from a transformed image defined by $f'(x') = f(x)$
      are equal to the corresponding scale-orientation channels
      $\Lambda^c_{\sigma_{0},\varphi}(f)(x)$ computed
      from the original image $f(x)$, with
      $\Lambda^c_{\sigma'_{0},\varphi'}(f')(x') = \Lambda^c_{\sigma_{0},\varphi}(f)(x)$,
      provided that the parameters of the networks are related according to
      $\sigma'_{0} = S \, \sigma_{0}$ and $\varphi' = \varphi +
      \theta$.
      Due to the general commutative property of convolution operations
      under spatial translations, the networks are also translation covariant.}
  \label{fig-sim-covariance_commutative}
\end{figure}

Consider two images $f \colon \bbbr^2 \rightarrow \bbbr$ and
$f' \colon \bbbr^2 \rightarrow \bbbr$ that are related according
to a joint scaling transformation and rotation of the form
\begin{equation}
  f'(x') = f(x) \quad\quad \mbox{for $x' = S_x \, R_{\theta} \, x$},
\end{equation}
 where $S_x$ is the spatial scaling factor and $\theta$ the rotation angle.
Then, the pure single-scale-orientation-channel representations
$F^c_{\sigma_0,\varphi,K}(x)$ and ${F'}^c_{\sigma'_0,\varphi',K}(x')$
of $f$ and $f'$, respectively, defined according to
(\ref{eq-def-final-layer-from-lambda})
\begin{align}
  \begin{split}
    F^c_{\sigma_0,\varphi,K} = \Lambda^c_{\sigma_{0},\varphi}(f),
  \end{split}\\
  \begin{split}
    {F'}^c_{\sigma'_0,\varphi',K} = \Lambda^c_{\sigma'_{0},\varphi'}(f'),
  \end{split}
\end{align}
are related according to
\begin{multline}
  \label{eq:simgaussderresnet-cov-relation}
  {F'}^c_{\sigma'_0,\varphi',K}(x') = \Lambda^c_{\sigma'_{0},\varphi'}(f')(x') =\\
  = \Lambda^c_{\sigma_{0},\varphi}(f)(x) = F^c_{\sigma_0,\varphi,K}(x),
\end{multline}
provided that the scale parameters $\sigma$ and $\sigma'$ and
the orientations $\varphi$ and $\varphi'$ are related according to
\begin{align}
  \begin{split}
    \sigma' = S_x \, \sigma,
  \end{split}\\
  \begin{split}
    \varphi' = \varphi + \theta.
  \end{split}
\end{align}
In addition, the underlying convolution operations with the 
Gaussian derivative kernels are also covariant under
reflections over the image domain. Thereby,
these pure single-scale-orientation-channels are covariant 
under the similarity group $\operatorname{Sim}^{+}(2)$. 
This property is visualised in the commutative diagram in 
Figure~\ref{fig-sim-covariance_commutative}, for an arbitrary 
similarity covariant deep network $\Phi$.

\subsubsection{Invariance property of the jointly pooled
  multi-scale-orientation-channel network under the direct similarity group}
  \label{sec-invariance-simgaussderresnet}

When we additionally consider the effects of the orientation pooling,
spatial pooling and scale pooling operations, it follows, by
construction, that the resulting jointly pooled responses will be truly
invariant under composed spatial scaling transformations, rotations
and translations.

The invariance properties of the orientation pooling and the
spatial pooling methods follow directly from the fact that they are
expressed as global max pooling methods over the respective domains.
The invariance property for the max pooling method over scales is also
as direct, while the invariance property of the logsumexp pooling
method over scales follows from the permutation-invariant property of
this scale pooling method.

The invariance properties for the scale
pooling methods do, however, only hold strictly provided that
the range of initial scale levels is extended to either
(i)~a continuum over all possible initial scale levels
$\sigma_0 \in \bbbr_+$ or to
(ii)~all, both positive and negative, powers of the scale ratio $\lambda$
between adjacent scale levels
\begin{equation}
  \sigma_{i,0} = \lambda^i \quad\quad i \in \bbbz.
\end{equation}
In the latter scale, with an infinite number of discrete scale levels,
the scale invariance property is, however, then restricted to only
hold for scaling factors $S_x$ that are integer powers of the
scale ratio $\lambda$:
\begin{equation}
  S_x \in
  \{ S \colon S = \lambda^{\nu}  \, \mbox{for some $\nu \in \bbbz$} \}.
\end{equation}
For other values of the scaling factor $S_x$, the resulting deep
network will then only lead to an approximation of scale invariance.

Thus, if we consider
two images $f \colon \bbbr^2 \rightarrow \bbbr$ and
$f' \colon \bbbr^2 \rightarrow \bbbr$ that are related according
to a joint scaling transformation and rotation of the form
\begin{equation}
  f'(x') = f(x) \quad\quad \mbox{for $x' = S_x \, R_{\theta} \, x$},
\end{equation}
where $S_x$ is the spatial scaling factor and $\theta$ the rotation angle.
Then, the jointly orientation and spatially pooled representations
of $f$ and $f'$, respectively,
defined according to (\ref{eq:max-pooling-over-scale-rot})
\begin{align}
  \begin{split}
    \text{logits}^{c}(f) =
    \operatorname{ScalePool}_{i\in I}(\Gamma_{\sigma_{i,0}}^{c}(f)),
  \end{split}\\
  \begin{split}
    \text{logits}^{c}(f') =
    \operatorname{ScalePool}_{i\in I}(\Gamma_{\sigma'_{i,0}}^{c}(f')),
  \end{split}
\end{align}
are equal:
\begin{equation}
  \text{logits}^{c}(f') = \text{logits}^{c}(f).
\end{equation}
Additionally, the resulting classifications from the network
\begin{align}
  \begin{split}
    \hat{c}(f) = \argmax_c \text{logits}^{c}(f),
  \end{split}\\
  \begin{split}
    \hat{c}(f') = \argmax_c \text{logits}^{c}(f'),
  \end{split}
\end{align}
are also equal:
\begin{equation}
  \hat{c}(f') = \hat{c}(f),
\end{equation}
thereby proving the invariance properties of the SimGaussDerResNet
under arbitrary compositions of translations, scaling transformations
and rotations, that is under the direct similarity group.

The SimGaussDerResNet architecture is, however, not reflection
invariant.

Concerning the validity of this result, it should be noted
that the covariance properties for continuous image data will, in
general, hold only if both the scale parameter $\sigma_0$
and the image orientation $\varphi$ are represented continuously.
In a discrete implementation, these parameters have to be sampled,
which will then imply that the corresponding
discrete implementation can only be an approximation.
Specifically, the degree of approximation will then depend on
how densely the scale and the orientation channels are sampled.

\subsection{Discrete implementation}

In the discrete case, the continuous Gaussian derivative operators 
in the layer definition in Equation~(\ref{eq-sc-rot-gauss-der-layer-2D})
are substituted by corresponding central difference operators 
$\delta_{x_i^{\alpha_i}}$, acting on the output from the previous
layer convolved with a discrete approximation $T(\cdot;\; \sigma)$ of the
Gaussian kernel.

\subsubsection{Discrete steerable Gaussian derivative layers and
  discrete steerable Gaussian derivative residual blocks}

The layer operator in the {\em discrete steerable Gaussian derivative layer\/}
can then be computed in terms of discrete directional derivative
approximation masks according to
\begin{align}
  \label{eq-sc-rot-gauss-der-layer-2D-discrete}
  \begin{split}
    (\mathcal{H}_{\bar{C},\sigma,\varphi} f)(x) =
    \relu
    \left(
      \left(
        \left(
          C_{0} +
          \sigma \, \Big(C_{\varphi} \, \delta_{\varphi} + C_{\varphi^{\bot}} \, \delta_{\varphi^{\bot}}\Big) +
          \vphantom{\frac{\sigma^{2}}{2} \, \Big(C_{\varphi \varphi} \, \delta_{\varphi \varphi} + 2 C_{\varphi \varphi^{\bot}} \, \delta_{\varphi \varphi^{\bot}} +   C_{\varphi^{\bot} \varphi^{\bot}} \, \delta_{\varphi^{\bot} \varphi^{\bot}}\Big)}
        \right.
      \right.
    \right.
  \end{split}\nonumber\\
  \begin{split}
    \left.
      \left.
        \left.
          \quad\quad
          \frac{\sigma^{2}}{2} \, \Big(C_{\varphi \varphi} \, \delta_{\varphi \varphi} + 2 C_{\varphi \varphi^{\bot}} \, \delta_{\varphi \varphi^{\bot}} +   C_{\varphi^{\bot} \varphi^{\bot}} \, \delta_{\varphi^{\bot} \varphi^{\bot}}\Big)
        \right) \times
      \right.
    \right.
  \end{split}\nonumber\\
  \begin{split}
    \left.
      \left.
        \quad\quad
        T(\cdot;\; \sigma) * f(\cdot)
        \vphantom{\frac{\sigma^{2}}{2} \, \Big(C_{\varphi \varphi} \, \delta_{\varphi \varphi} + 2 C_{\varphi \varphi^{\bot}} \, \delta_{\varphi \varphi^{\bot}} +   C_{\varphi^{\bot} \varphi^{\bot}} \, \delta_{\varphi^{\bot} \varphi^{\bot}}\Big)}
      \right)(x)
    \right),
  \end{split}
\end{align}
where
$\bar{C} =
\{ C_0, C_{\varphi}, C_{\varphi^{\bot}},
C_{\varphi\varphi}, C_{\varphi \varphi^{\bot}},
C_{\varphi^{\bot}\varphi^{\bot}} \}$
constitute the weights to be learned, and
$\delta_{\varphi^{\alpha} (\varphi^{\bot})^{\beta}}$ are 
$3 \times 3$-masks for discrete approximations of the
first- and second-order directional derivatives, as will be further
described below.

By coupling two such layers in cascade, and complementing with a skip
connection as well as corresponding batch normalisation operators,
we can, with the operator $\overline{\mathcal{H}}_{\bar{C}_2,\sigma,\varphi}$
denoting the operator $\mathcal{H}_{\bar{C}_2,\sigma,\varphi}$
without the $\relu$ stage, express 
the {\em discrete steerable Gaussian derivative residual block\/}
as the composed operation
\begin{multline}
  ({\cal N}_{\bar{C}_1,\bar{C}_2,\sigma, \varphi} f)(x) = \\
  = \relu(f(x) +
         \operatorname{BN}(
            \overline{\mathcal{H}}_{\bar{C}_2,\sigma,\varphi}
               \operatorname{BN}(\mathcal{H}_{\bar{C}_1,\sigma,\varphi} f(\cdot)))(x)).
\end{multline}
In the definition of the SimGaussDerResNet architecture described in
Section~\ref{sec-single-sc-chan-network}, we then
(i)~for $k \in \{ 1, K \}$ replace the first and the final
continuous steerable Gaussian
derivative layer operators
${\cal G}_{w_k,\sigma_k,\varphi_j}$ by discretisations
of the form $\mathcal{H}_{\bar{C}_k,\sigma_k,\varphi_j}$, and
(ii)~for $k \in [2, K-1]$ replace the intermediate
steerable Gaussian derivative residual block operators
${\cal M}_{w_{2k-2},w_{2k-1},\sigma_k,\varphi_j}$ by
discretisations of the form
${\cal N}_{\bar{C}_{2k-2},\bar{C}_{2k-1},\sigma_k, \varphi_j}$.

\subsubsection{Discrete directional derivative approximation masks}
             
Following the notation in Section~5.2 in
Lindeberg~(\citeyear{Lin24-JMIV-discgaussder}),
the above mentioned discrete directional derivative
masks can be expressed as follows concerning the first-order
directional derivatives
(Lindeberg~\citeyear{Lin24-JMIV-discgaussder}, Equations~(166)--(167))
\begin{align}
  \begin{split}
    \delta_{\varphi}
     = & \cos \varphi \, \delta_x + \sin \varphi \, \delta_y,
  \end{split}\\
  \begin{split}
   \delta_{\varphi^{\bot}}
    = & - \sin \varphi \, \delta_x + \cos \varphi \, \delta_y.
  \end{split}
\end{align}
and according to the following concerning the second-order
directional derivatives
(Lindeberg~\citeyear{Lin24-JMIV-discgaussder}, Equations~(168)--(170))
\begin{align}
  \begin{split}
    \delta_{\varphi\varphi}
    = & \cos^2 \varphi \, \delta_{xx} + 
            2 \cos \varphi \, \sin \varphi \, \delta_{xy} + 
            \sin^2 \varphi \, \delta_{yy},
     \end{split}\\
   \begin{split}
    \delta_{\varphi \varphi^{\bot}}
    = & \cos \varphi \, \sin \varphi \, (\delta_{yy} - \delta_{xx})
           + (\cos^2 \varphi - \sin^2 \varphi) \, \delta_{xy},
  \end{split}\\
  \begin{split}
    \delta_{\varphi^{\bot} \varphi^{\bot}}
     = & \sin^2 \varphi \,  \delta_{xx} 
             - 2 \cos \varphi \, \sin \varphi \, \delta_{xy} 
             + \cos^2 \varphi \,  \delta_{yy}.
  \end{split}
\end{align}
The underlying first-order discrete derivative approximation masks
along the Cartesian coordinate directions are, in turn, given by
\begin{align}
  \begin{split}
     \delta_x &
     = \left(
           \begin{array}{ccc}
              0       &  0 &   0 \\
              -\tfrac{1}{2} &  0 & +\tfrac{1}{2} \\
              0       & 0  & 0
           \end{array}
         \right),
   \end{split}\\
  \begin{split}
     \delta_y &
     = \left(
           \begin{array}{ccc}
               0 & +\tfrac{1}{2} & 0 \\
               0 &  0                 & 0 \\
               0 & -\tfrac{1}{2} & 0
           \end{array}
         \right),
   \end{split}
\end{align}
and the second-order discrete derivative approximation masks given by
\begin{align}
  \begin{split}
     \delta_{xx} &
     = \left(
           \begin{array}{ccc}
              0   & 0   & 0 \\
              +1 & -2 & +1 \\
              0   & 0   & 0 
           \end{array}
         \right),
   \end{split}\\
  \begin{split}
     \delta_{xy} &
     = \left(
           \begin{array}{ccc}
              -\tfrac{1}{4} & 0 & +\tfrac{1}{4} \\
              0                  & 0 &  0 \\
              +\tfrac{1}{4} & 0 & -\tfrac{1}{4} 
           \end{array}
         \right),
   \end{split}\\
  \begin{split}
     \delta_{yy} &
     = \left(
           \begin{array}{ccc}
               0 & +1 & 0 \\
               0 & -2 & 0 \\
               0 & +1 & 0
           \end{array}
         \right).
   \end{split}
\end{align}

\subsubsection{Gains in computational efficiency obtained by
  using the proposed approach for computing discrete approximations
  of directional derivatives}

By this use of very compact difference operators of small spatial
support, we can with a very low computational effort compute
discrete approximations of the directional Gaussian derivative
operators for multiple orientations $\varphi$.
The reason for this is that the underlying spatial smoothing
operation of large support can be {\em shared\/} between the different
orientation channels, which thereby substantially reduces the
amount of computational work compared to a brute-force application
of multiple explicit directional derivative approximation kernels of full
filter size.

Compared to an implementation based on linear combinations of
an explicitly computed basis of partial derivatives along the Cartesian
coordinate directions, this form of implementation also saves
a substantial amount of work, since we do not have to compute
the discrete approximations of the partial derivative responses
in terms of explicit convolution operations.

\subsubsection{Discrete Gaussian smoothing}

For practical purposes, we perform the spatial smoothing using
separable convolution with the discrete analogue of the Gaussian
kernel, in one dimension given by
(Lindeberg \citeyear{Lin24-JMIV-discgaussder})
\begin{equation}
  T(n;\; \sigma) = e^{-\sigma^2} I_n(\sigma^2),
\end{equation}
where $I_n$ are the modified Bessel functions of integer order,
see Abramowitz and Stegun (\citeyear{AS64}).
By using this type of discrete smoothing kernel, the axiomatic scale-space
properties, that uniquely restrict the continuous scale-space kernels to
be Gaussian kernels, are transferred to also hold for the discrete
implementation, see Lindeberg (\citeyear{Lin90-PAMI,Lin93-Dis})
for explicit proofs.

A main motivation for using this method for discretising the
continuous Gaussian kernel in this work is that this approach has in
Lindeberg (\citeyear{Lin24-JMIV-discgaussder,Lin25-FrontSignProc})
and Perzanowski and Lindeberg (\citeyear{PerLin25-JMIV})
been shown to constitute the best choice out of a larger
set of discrete approximation methods comprising
(i)~sampled Gaussian derivative kernels,
(ii)~integrated Gaussian derivative kernels or
(iii)~convolution with the normalised sampled Gaussian kernel complemented
with central differences or (iv)~convolution with the integrated
Gaussian kernel complemented with central differences.

\subsection{Spatial subsampling and hybrid pyramid representation}
\label{sec-theory-sub-hybrid}

Regular deep convolutional neural networks often make use of
spatial max pooling over small neighbourhoods to reduce the
spatial size of the image data in the feature maps at higher
layers in the hierarchy.
This reduces the overall computational and memory costs, 
while often preserving prominent features.
This construction is conceptually very similar to image pyramids,
as successive pooling stages produce progressively coarser
spatial representations, with hopefully increasingly more meaningful features.

\subsubsection{Subsampling operations in pyramids and deep networks}

In classical computer vision, the spatial subsampling operation 
used in the context of image pyramids is typically defined as:
\begin{equation}
  \label{eq-subsample-classic}
  \operatorname{SubSample}(L)(x) = L(n \, x),
\end{equation}
where the downsampling factor $n = 2$ is often a standard default.
For ResNets in deep learning, subsampling based on spatial max pooling
is commonly used, and given a pooling region $\mathcal{R}_{i,j}$ such 
an operation can be defined as:
\begin{equation}
  \label{eq-subsample-resnet}
  \operatorname{SubSample}_{\max}(X) 
  = \max_{(u,v) \in \mathcal{R}_{i,j}} X_{u,v,c},
\end{equation}
often using a 2$\times$2 pooling window.

For the GaussDerResNet and SimGaussDerResNet architectures,
we will also introduce such a max-pooling-based spatial subsampling
operation, to reduce the image size towards higher layers in the
hierarchy.

\subsubsection{Compensating the scale levels in GaussDerResNets and
  SimGaussDerResNets to the effect of spatial subsampling}

When the feature maps are downsampled to coarser resolution,
the scale parameters according to
Equation~(\ref{eq-incr-scales-later-stages-single-sc-chann-network})
for the Gaussian-derivative-based receptive fields in the different
layers do also need to be compensated in a corresponding manner.
If the subsampling stage is placed after the $m$th residual block,
then the geometric progression of scale levels becomes
\begin{equation}
  \label{eq-scales-after-subsample}
  \sigma_k = \mu \, \sigma_0 \, r^{k-1}, \quad k > m+1
\end{equation}
where $\mu$ represents the subsampling factor. As the spatial
max pooling operation downsamples the image by a factor of 2,
a default value would be to use $\mu = 0.5$.
In our experiments, we will, however, also consider other values
of $\mu$, as we have empirically found that slightly larger receptive fields 
after the spatial subsampling operations may indeed improve both the
accuracy and scale generalisation properties in the network.

\subsubsection{Placement of the subsampling stages in the deep hierarchy}

Similar to the use of a subsampling ratio $\rho$ in the hybrid pyramid 
representation to determine the exact placements of the subsampling
stages in a hybrid pyramid (Lindeberg and Bretzner \citeyear{LB03-SCSP}),
the locations of the max-pooling-based subsampling stages in the
network influence the scale estimation and consistency properties
of the network, thereby affecting the scale generalisation properties
of the network.

\subsubsection{Additional spatial smoothing in connection with the
  max-pooling-based subsampling stages}

Similar to the way low-pass filtering with either binomial kernels
or the discrete analogue of the Gaussian kernel are used prior to
the subsampling stages in a hybrid pyramid
(Lindeberg and Bretzner \citeyear{LB03-SCSP}),
we will here also
investigate the effects of using additional low pass filtering
with the discrete analogue of the Gaussian  kernel before
(pre-smoothing) or after (post-smoothing) the spatial 
subsampling stages in the SimGaussDerResNets to suppress
potential downsampling artefacts.

\section{Datasets} 
\label{sec-datasets}

In our experimental evaluations, a main goal will be to investigate
the simultaneous generalisation properties of the proposed
SimGaussDerResNets to image scales and orientations not seen 
during training. To investigate this, the SimGaussDerResNets
will be evaluated on a new benchmark dataset with systematic
augmentations over scaling transformations and rotations:
\begin{itemize}
\item
  the rescaled and reoriented Fashion-MNIST dataset.
\end{itemize}
This new dataset is designed to have a training set containing images 
at a single original scale (the size factor 1) and for one single orientation
(with direction angle $\varphi= 0$), 
while many copies of the test set are systematically created, with each copy 
rescaled and rotated by a new set of the combined size factor and direction angle. 
Specifically, each test set is defined by a corresponding pair of parameters 
from the collection of possible size factors and direction angles $(S_{x}, R_{\theta})$, 
with a copy of the test set existing for each pair of scales and orientations in 
the following Cartesian product:
\begin{multline}
\label{eq:dataset-sc-rot-factors}
   \{S_x : 2^{-\frac{3}{4}} \leq S_x \leq 2 \text{, } S_x = \sqrt[\leftroot{0}\uproot{1}4]{2}^{n} \text{ for } n \in \mathbb{Z}\} \times \\
   \{ \theta : 0 \leq \theta < 2\pi \text{, } \theta = n
   \tfrac{\pi}{36} \text{ for } n \in \bbbz \}.
\end{multline}
Here, the size factors are integer powers of the relative scaling factor 
$\sqrt[\leftroot{0}\uproot{1}4]{2}$ and within the range $[2^{-\frac{3}{4}}, 2]$, 
while the direction angles are spread out in a uniform additive manner 
with the increment $\Delta \theta = \frac{\pi}{36}$ (5 degrees) and within 
the range $[0, 2\pi[$. Smaller size factors are not included as the object 
size would become too small for accurate transformations.

For experimentally studying the effects of incorporating a spatial subsampling 
operation into the GaussDerResNets, we additionally use the rescaled 
Fashion-MNIST, CIFAR-10 and STL-10 datasets previously defined in 
Perzanowski and Lindeberg (\citeyear{PerLin25-JMIV,PerLin26-JMIV})%
\footnote{These rescaled CIFAR-10 and STL-10 datasets have been generated 
by extending the original versions of these datasets, see Krizhevsky and 
Hinton (\citeyear{KriHin09-CIFAR}) and Coates et al.\ (\citeyear{CoatNgLee11-PMLR}).},
without explicit variabilities over image orientations.

\begin{figure*}[htbp]
   \centering 
    \begin{tabular}{cccccccccc}
      \includegraphics[width=0.083\textwidth]{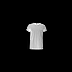} &
      \hspace{-2.7mm}
      \includegraphics[width=0.083\textwidth]{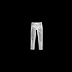} &
      \hspace{-2.7mm}
      \includegraphics[width=0.083\textwidth]{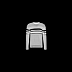} &
      \hspace{-2.7mm}
      \includegraphics[width=0.083\textwidth]{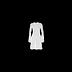} &
      \hspace{-2.7mm}
      \includegraphics[width=0.083\textwidth]{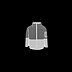} &
      \hspace{-2.7mm}
      \includegraphics[width=0.083\textwidth]{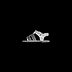} &
      \hspace{-2.7mm}
      \includegraphics[width=0.083\textwidth]{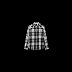} &
      \hspace{-2.7mm}
      \includegraphics[width=0.083\textwidth]{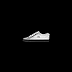} &
      \hspace{-2.7mm}
      \includegraphics[width=0.083\textwidth]{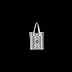} &
      \hspace{-2.7mm}
      \includegraphics[width=0.083\textwidth]{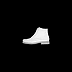} 
      \\
    \end{tabular} 
    \smallskip
    A single training sample from each class (size factor 1 and orientation 0)

  \vspace{1mm}
  
    \begin{tabular}{ccccccccc}
      \hspace{4.2mm}
      \includegraphics[width=0.083\textwidth]{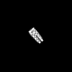} &
      \hspace{-1.7mm}
      \includegraphics[width=0.083\textwidth]{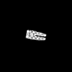} &
      \hspace{-1.7mm}
      \includegraphics[width=0.083\textwidth]{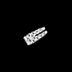} &
      \hspace{-1.7mm}
      \includegraphics[width=0.083\textwidth]{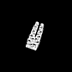} &
      \hspace{-1.7mm}
      \includegraphics[width=0.083\textwidth]{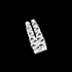} &
      \hspace{-1.7mm}
      \includegraphics[width=0.083\textwidth]{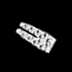} &
      \hspace{-1.7mm}
      \includegraphics[width=0.083\textwidth]{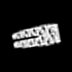} &
      \hspace{-1.7mm}
      \includegraphics[width=0.083\textwidth]{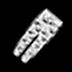} &
      \\
    \end{tabular} 
    \smallskip
    Representative test sample at different size factors and orientations
    
    \caption{A collage for the rescaled and reoriented Fashion-MNIST dataset.
    The top row shows training samples from each one of the 10 classes, with  
    the training set by default at size factor 1 and orientation 0.
    In the bottom row, a single test sample is shown for different representative 
    pairs of transformations. From left to right, the size factors are increasing 
    from $2^{-\frac{3}{4}}$ to 2 with a relative scaling factor 
    $\sqrt[\leftroot{0}\uproot{1}4]{2}$ and orientations from $\frac{2\pi}{9}$ (40 degrees) 
    to $\frac{16\pi}{9}$ (320 degrees), visualised with an increment 
    $\Delta \theta = \frac{2\pi}{9}$ (40 degrees). The actual dataset uses the 
    increment $\Delta \theta = \frac{\pi}{36}$ (5 degrees).}
  \label{fig-rot-fashion-dataset-collage}
\end{figure*}

\subsection{The rescaled and reoriented Fashion-MNIST dataset}

The rescaled Fashion-MNIST dataset (Perzanowski and Lindeberg 
\citeyear{PerLin25-JMIV}) consists of grayscale images of fashion items 
belonging to 10 different classes of clothing, with each sample containing 
a single centred object of fixed size on a black background. The 
training set is the same as the original Fashion-MNIST dataset 
(Xiao et al.\ \citeyear{ZiaRasVol-arXiv}), but the test set has been 
copied, with each copy rescaled by a different size factor. All images 
have been zero padded to the size 72$\times$72 pixels, to achieve a consistent 
image size across all the copies of the test set. The images in the
training set have also been zero padded to the same size.

The rescaled and reoriented Fashion-MNIST dataset, that we introduce 
here, was generated by taking the rescaled Fashion-MNIST dataset, 
and extending it further with systematic orientation variations in the 
test set, for a dense range of angles. Specifically, in addition to
the rescaled copies of the test set in the rescaled Fashion-MNIST dataset, 
copies of the images in the test set have been added with a
variability over the orientation dimension, meaning that after
resizing, the images are additionally rotated by a fixed angle. 
A copy of the test set exists for each pair of possible size factors 
and direction angles $(S_{x}, R_{\theta})$, in the range defined 
by Equation~(\ref{eq:dataset-sc-rot-factors}), making this dataset 
significantly more systematic than the version proposed in Gao et 
al.\ (\citeyear{Gao22-deformation-arxiv}). See 
Figure~\ref{fig-rot-fashion-dataset-collage} for a visual illustration 
of some of the training and test set samples. 

The dataset is split into 50~000 training samples, 10~000 
validation samples, and 10~000 test samples (per copy of the test set).

\section{Network architecture design and training}
\label{sec-training-procedure}

In this section, we describe the architectural parameters of the
proposed SimGaussDerResNets
(meaning the multi-scale-and-orientation-channel GaussDerResNets)
and the associated training parameters used throughout the experiments,
with Table~\ref{tab:model-parameters} summarising the main settings.

These parameters were determined by a localised parameter search,
to find settings that lead to good performance and generalisation properties.
Specifically, the parameters defining the scale- and orientation-channels, meaning
the initial scale values, the relative scale ratios and the
orientation angles, have been chosen to provide a sufficient 
coverage for the considered datasets.

For characterising specific properties of the scale selection or
orientation selection mechanisms, reduced multi-channel
GaussDerResNets are also defined, then limited to only performing
expansion over either the scale or the orientation dimension,
while collapsing the other dimension to a 
single channel accordingly. Then, the initial scale value $\sigma_{1,0} = 1$ is used for 
the single-scale-channel networks, and the orientation $\varphi_{1} = 0$ is used for the
single-orientation-channel networks.

For orientation pooling, the networks use max pooling over the orientations.
For scale pooling, the networks use logsumexp pooling over scales,
motivated by the empirical finding in
Perzanowski and Lindeberg (\citeyear{PerLin26-JMIV})
that logsumexp pooling was found to constitute a more reliable mechanism for
scale pooling than either max pooling or average pooling.

For the spatial selection stage, central pixel extraction is used, where the 
mean of the $2 \times 2$ central image region is selected as output, as 
on the Fashion-MNIST dataset it has been found to provide additional 
regularisation and prior knowledge that aids convergence and prevents 
the network from getting distracted by unnecessary features.

For training the networks, we used the AdamW optimiser and the cross-entropy loss, 
together with He weight initialisation. The learning rate followed a cosine decay.
Random horizontal flipping with probability 0.5 was performed during training, 
which implies that reflection invariance was learned from data, also
serving as a form of data augmentation to increase the amount of
training data, while still not affecting the ability to test
generalisation to novel scales and image orientations, which
constitute the main target goals in this treatment.

The chosen values for the other regularisation methods are summarised
in Table~\ref{tab:model-parameters}, 
along with the settings for label smoothing and scale-channel dropout
according to Perzanowski and Lindeberg (\citeyear{PerLin25-JMIV}).

For the experiments on spatial subsampling, the parameters and settings described 
in Section~5 in Perzanowski and Lindeberg (\citeyear{PerLin26-JMIV}) were
used for every considered dataset. The parameters related to spatial 
subsampling itself, meaning the subsampling factor, the placement of the subsampling 
stage and the low pass filtering settings, are specified in connection
with the corresponding experimental sections.

\begin{table*}[hbtp]
  \centering
  \begin{tabular}{lcc}
       \hline
       \textbf{Model Parameters} & \textbf{Symbol} & \textbf{joint Fashion-MNIST} \\ 
       \hline
       Number of scale channels & $N$ & 6 \\ 
       Initial scale value range & [$\sigma_{i,0}$] & [$\sqrt{2}^{-3},2$]  \\
       Adjacent scale level ratio & $\lambda$ & $\sqrt{2}$  \\ 
       Relative scale ratio & $r$ & 1.13 \\  
       Orientation range (dense) & [$\varphi_{j}$] & [0,$\frac{15\pi}{8}$] \\ 
       Orientation spacing (dense) & $\Delta \varphi$ & $\frac{\pi}{8}$  \\
       Relative truncation error bound & $\epsilon$ & 0.01  \\ 
       Number of layers & $K$ & 18 \\ 
       Intermediate feature channels & $c$ & 1-48-24-$\overline{32}$-$\overline{48}$-$\overline{64}$-128-10  \\ 
       Spatial selection method & - & \text{central pixel}  \\ 
       Zeroth-order term & - & \text{without}  \\ 
       Subsampling stage type & - & \text{max pooling}  \\
       Subsampling stage placement & - & \text{After $6$th block}  \\
       Subsampling factor & $\mu$ & 0.55 \\ 
       Number of network parameters & - & 295k  \\ 
       Input image size & - & 1$\times$72$\times$72  \\ 
       \hline \hline
       \textbf{Training Parameters} &  &   \\ 
       \hline
       Epochs & - & 35   \\
       Batch size & - & 10  \\ 
       Initial learning rate & - & 0.01  \\ 
       Number of warm-up epochs & - & 0 \\ 
       Weight decay & - & 0.025 \\ 
       Label smoothing factor & - & 0.1  \\ 
       Scale channel dropout factor & - & 0.2  \\ 
       \hline
  \end{tabular}
  \caption{Main parameter values and training configurations, for all experiments 
    involving SimGaussDerResNets on the rescaled and reoriented
    Fashion-MNIST dataset. For the non-dense 
    orientation-channel networks, the reorientation spacing factor $\Delta \varphi$ 
    is instead changed to $\frac{\pi}{4}$, with the corresponding
    range of orientations [0,$\frac{7\pi}{4}$]. For the multi-orientation-channel 
    GaussDerResNets, without expansion of the receptive field shapes over 
    the scale parameter, the corresponding relevant parameters are the same 
    as for the SimGaussDerResNets.
    In the table, a line over a number indicates that two neighbouring blocks use 
    the given feature channel number, while a double line means that
    three neighbouring blocks use the same value.}
  \label{tab:model-parameters}
\end{table*}

\section{Experiments}
\label{sec-experiments}

\subsection{Influence of spatial subsampling operations on scale generalisation}

To investigate the effect of spatial subsampling on scale
generalisation, we compared the performance across different
scales of GaussDerResNets with or without spatial subsampling.

Specifically, we studied
the influence of multiplying the scale parameter $\sigma$ in each
layer after the subsampling operation by a subsampling factor,
where the default value would be $\mu = 1/2$ but the empirically determined
value $\mu = 0.55$ turns out to lead to slightly better results. We also studied
the effects of using  additional pre-, post- or no low pass filtering 
in connection with the spatial subsampling operation.

In the first experiment, three multi-scale-channel GaussDerResNets 
were trained, one for each of the rescaled Fashion-MNIST, 
CIFAR-10 and STL-10 datasets. Additionally, similar networks were trained 
with a single subsampling stage. All the models used the corresponding 
parameters and settings as described in Section~5 in Perzanowski and 
Lindeberg (\citeyear{PerLin26-JMIV}) and were based on logsumexp 
pooling over scales, with the initial scale values
$\sigma_{i,0} \in \{1/(2\sqrt{2}), 1/2$, $1/\sqrt{2}, 1, \sqrt{2}, 2\}$
for the scale channels.
For the subsampling stage, the subsampling factor $\mu = 0.55$ was found 
to be a good choice, and led to better results than the other default
choice of the subsampling factor $\mu = 1/2$.

In a regular hybrid pyramid image representation, the image needs to be 
sufficiently smoothed before subsampling can be applied. Therefore, 
in a second experiment, variants of the GaussDerResNets with subsampling 
in the first experiment were trained, with different settings regarding
low pass filtering and the subsampling factor $\mu$.

\begin{figure*}[hbtp]
  \begin{center}
    \begin{subfigure}{0.32\textwidth}
        \centering
        \includegraphics[width=\linewidth]{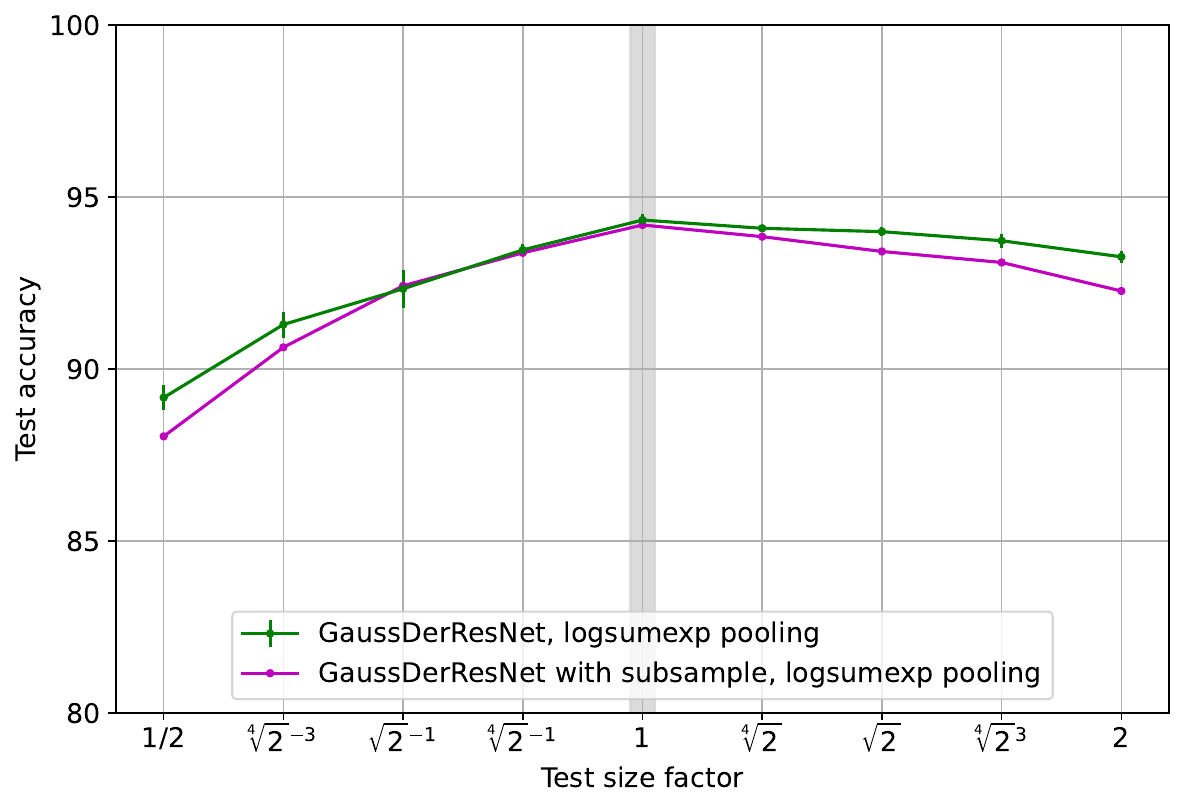}
        \caption{Fashion-MNIST}
        \label{fig:subfig-fashion-subsample-comp-main}
    \end{subfigure}
    \hfill
    \begin{subfigure}{0.32\textwidth}
        \centering
        \includegraphics[width=\linewidth]{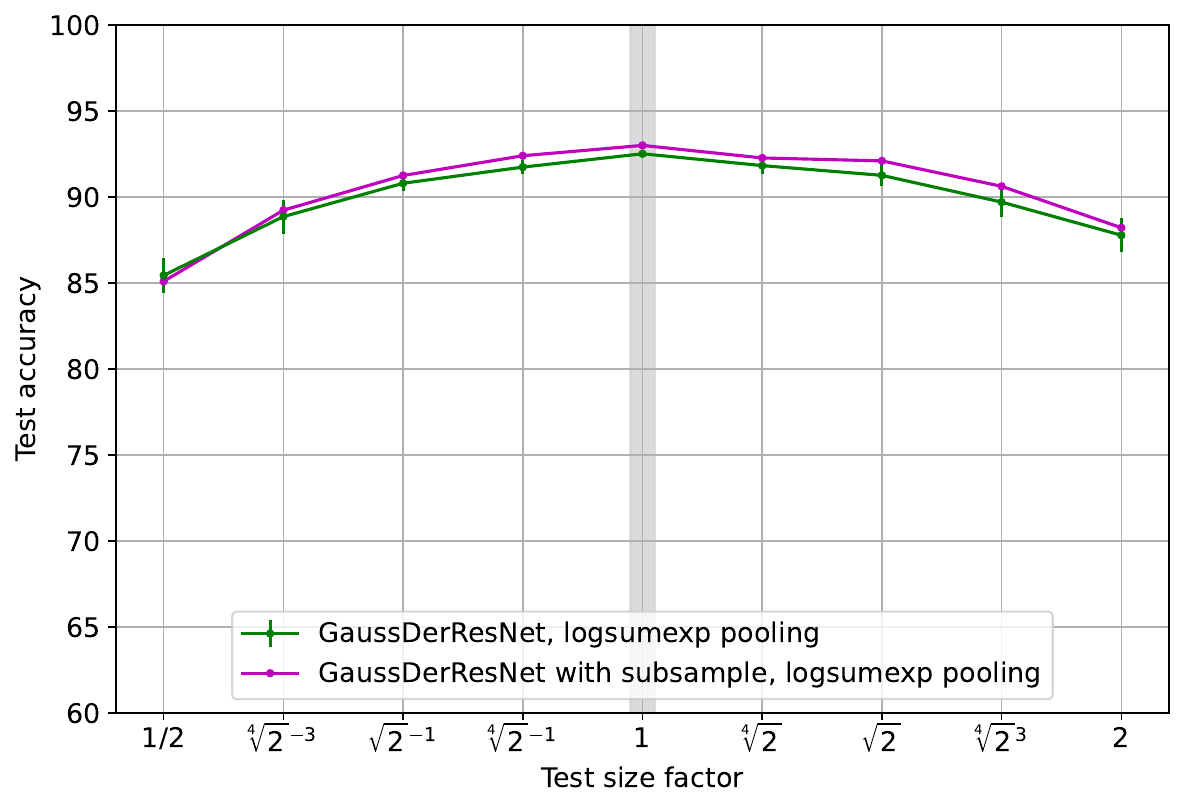}
        \caption{CIFAR-10}
        \label{fig:subfig-cifar10-subsample-comp-main}
    \end{subfigure}
    \hfill
    \begin{subfigure}{0.32\textwidth}
        \centering
        \includegraphics[width=\linewidth]{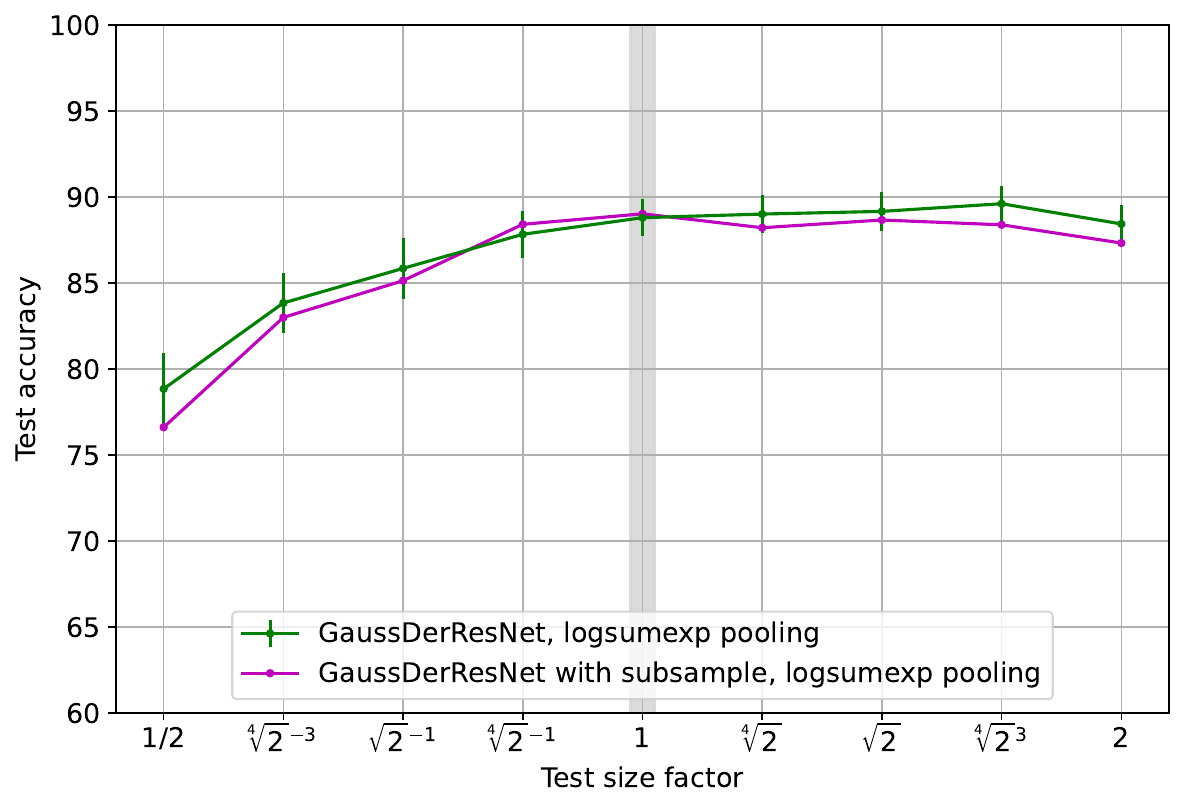}
        \caption{STL-10}
        \label{fig:subfig-stl10-subsample-comp-main}
    \end{subfigure}
  \end{center}
  \caption{Comparison between the scale generalisation curves for 
  multi-scale-channel GaussDerResNets defined either with or without 
  a spatial subsampling stage (with no low pass filtering) on the rescaled 
  (i)~Fashion-MNIST, (ii)~CIFAR-10 and (iii)~STL-10 datasets. The 
  networks are based on logsumexp pooling over scales, and when 
  subsampling is used the subsampling factor is set to $\mu = 0.55$. The 
  subfigures show the average accuracy and the error bars for the 
  standard deviation across 5 independent runs, for networks without 
  subsampling. Following the standard method for evaluating these 
  networks, training data at the original scale (size factor 1) was used 
  during training. Evaluation was then performed on rescaled copies 
  of the test set, with one copy per each size factor over the range 
  1/2 between 2. From the resulting curves, we can see that the 
  networks with a single spatial subsampling stage have roughly 
  comparable scale generalisation properties to the networks without 
  a corresponding subsampling stage.}
  \label{fig-gaussresnet-subsample-comp-main}
\end{figure*}

As we can see in Figure~\ref{fig-gaussresnet-subsample-comp-main},
adding a single subsampling stage results in roughly comparable 
scale generalisation performance. For the Fashion-MNIST and STL-10 
datasets, we can see a minor drop for both smaller and larger size factors for 
the network with spatial subsampling. For the rescaled CIFAR-10 dataset, 
the scale generalisation properties remain similar when spatial subsampling is used.
Furthermore, a slight improvement in peak performance can be observed, 
mainly due to the subsampling factor $\mu$ being larger than 0.5, 
resulting in relatively larger receptive fields in the final layers.

Table~\ref{tab:subsample-setting-comparison-table} shows the 
effect that low pass filtering and varying the subsampling factor have on 
the scale generalisation performance of the GaussDerResNets.
The low pass filtering is performed with $\sigma_{i, \text{smooth}} = [\sqrt{2}^{-3},2]$, 
for the $i$th scale channels. We can see that values of $\mu$ larger 
than 1/2 achieve better scale generalisation, while post-smoothing 
typically generalises better than pre-smoothing.

\begin{table*}[htbp]
  \centering
  \begin{tabular}{lccc}
    \hline
    \textbf{Type of filtering} & $\mu = 0.5$ & $\mu = 0.55$ & $\mu = 0.6$ \\ 
    \hline 
    No low pass filtering
    & $\{87.94\%, 94.28\%, 92.21\% \}$
    & $\{88.04\%, 94.19\%, 92.27\% \}$
    & $\{88.02\%, {\bf 94.64\%}, 92.80\% \}$ \\ 
    Pre-subsample-smoothing
    & $\{86.14\%, 94.21\%, 92.48\% \}$
    & $\{87.44\%, 94.52\%, 92.23\% \}$
    & $\{88.04\%, 94.29\%, 91.63\% \}$ \\ 
    Post-subsample-smoothing
    & $\{82.73\%, 94.43\%, 92.80\% \}$
    & $\{87.60\%, 94.34\%, {\bf 93.03\%} \}$
    & $\{{\bf 88.48\%}, 94.32\%, 92.68\% \}$ \\  \hline
  \end{tabular}
  \caption{Performance of multi-scale-channel GaussDerResNets with a single 
    subsampling layer, on test size factors [1/2, 1, 2] for different subsampling 
    factors $\mu$ and low pass filtering methods, on the rescaled Fashion-MNIST 
    dataset. Each test accuracy entry in the table is organised as a set
    at the corresponding size factors ($\{1/2, 1, 2 \}$).
    The low pass filtering is performed with
    $\sigma_{i,\text{smooth}} = [\sqrt{2}^{-3},2]$, for the $i$th scale channels.
    From these results, we can see that $\mu$ values larger than 1/2
    achieve better scale generalisation, while post-smoothing typically
    leads to better scale generalisation than pre-smoothing.
    (Bold font represents the best results for each spatial size factor
    in the test data.)}
  \label{tab:subsample-setting-comparison-table}
\end{table*}

\subsubsection{Influence of the placement of the spatial subsampling
  stages on scale generalisation}

Following up on the theoretical modeling aspects of spatial subsampling 
covered in Section~\ref{sec-theory-sub-hybrid}, we investigate the effect 
that the single subsampling stage placement has on scale generalisation.

In this experiment, we train GaussDerResNet networks with multiple 
scale-channels, $\sigma_{i,0} \in \{1/(2\sqrt{2}), 1/2$, $1/\sqrt{2}, 1, \sqrt{2}, 2\}$, 
and a single spatial subsampling layer (with $\mu = 0.6$), placed at 
a different level in each of the networks. Training and evaluation are performed 
on the rescaled Fashion-MNIST dataset.

\begin{figure}[ht]
  \begin{center}
    \includegraphics[width=0.48\textwidth]{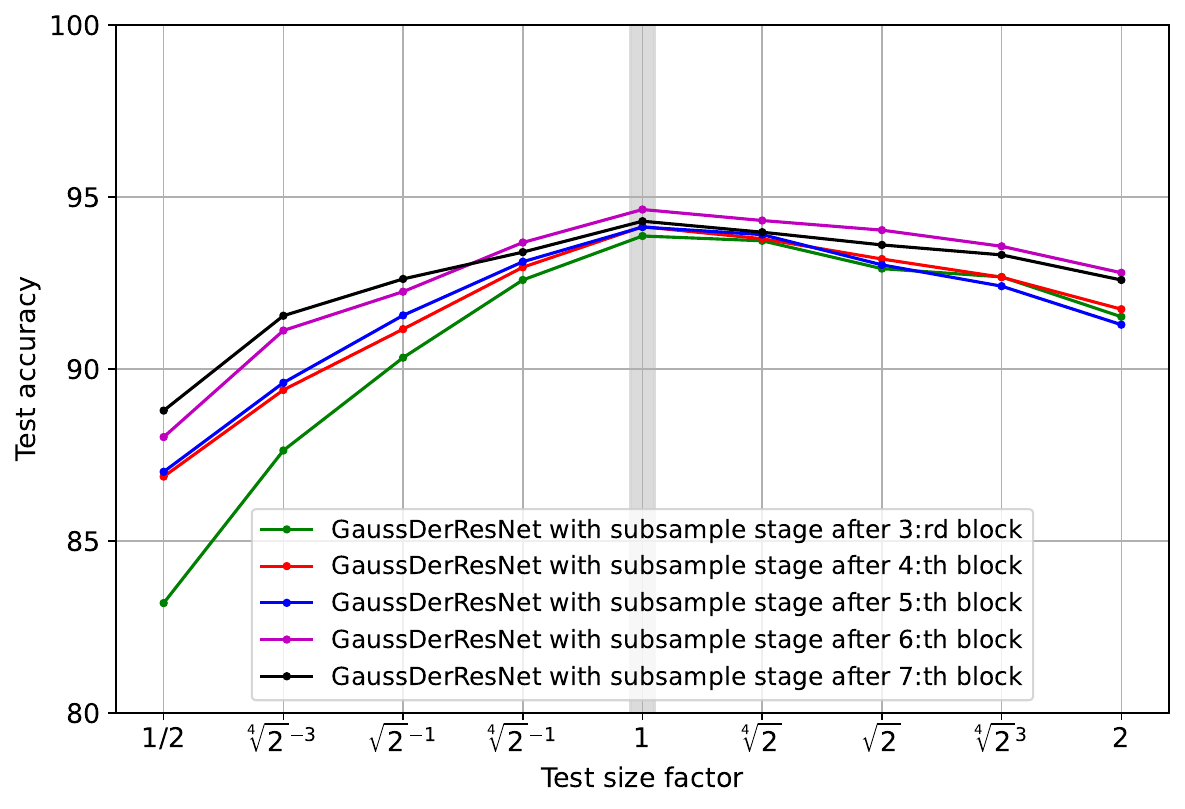}
  \end{center}
  \caption{Scale generalisation curves, showing the test accuracy for
    multi-scale-channel GaussDerResNets based on logsumexp pooling
    over scales and with a single  subsampling layer (with $\mu = 0.6$),
    for the rescaled Fashion-MNIST dataset. 
    The curves represent networks with the subsampling stage placed either after 
    the $3$rd, $4$th, $5$th, $6$th, or $7$th residual block. Training was done
    on data for the size factor 1, while the testing systematically
    covered all the single size factors ranging from 1/2 to 2.
    The resulting curves show that best scale generalisation performance is 
    achieved by placing the subsampling layer after the $6$th
    or the $7$th residual block.}
  \label{fig-gaussresnet-sub-stage-pos-gen-main}
\end{figure}

From the corresponding results in Figure~\ref{fig-gaussresnet-sub-stage-pos-gen-main}, 
we can see that placing the subsampling layer close to the output of the 
network, meaning after the $6$th or $7$th residual block, results in the 
best scale generalisation. Placing the stage earlier results in a notable 
drop in scale generalisation at small size factors.

\subsection{Influence of the density of the orientation channels}
\label{sec-orient-fashion-main}

In this section, we investigate how the density of the orientation channels 
affects the orientation generalisation abilities of the multi-orientation-channel 
GaussDerResNets on the rescaled and reoriented Fashion-MNIST dataset.
Specifically, we evaluate the orientation generalisation for a
dense set of orientation channels spaced by $\frac{\pi}{36}$ (5 degrees): 
$\{\varphi \colon \varphi = n\frac{\pi}{36}, 0 \leq
\varphi < 2\pi,\; n \in \bbbz\}$. 
This differs from most previous approaches in the literature, where the 
covariance properties of deep networks are instead studied
with a much more sparse sampling of the rotation group,
for example, only considering angles that are multiples
of either $\pi/2$ or $\pi/4$.

For this purpose, we trained two multi-orientation-channel GaussDerResNets 
based on max pooling over the orientation channels, without any 
spatial subsampling. One network uses the orientation spacing 
$\Delta \varphi = \frac{\pi}{4}$ (45 degrees) between adjacent orientation 
channels and the other uses a $\Delta \varphi = \frac{\pi}{8}$ (22.5 degrees) 
increment between the adjacent orientation channels.
This experiment was performed with a single-scale-channel, meaning 
with the initial scale level $\sigma_{0} = 1$, trained for 40 epochs 
at batch size 32.

\begin{figure}[ht]
  \begin{center}
    \textit{\quad\quad Orientation generalisation on reoriented Fashion-MNIST}
    \includegraphics[width=0.48\textwidth]{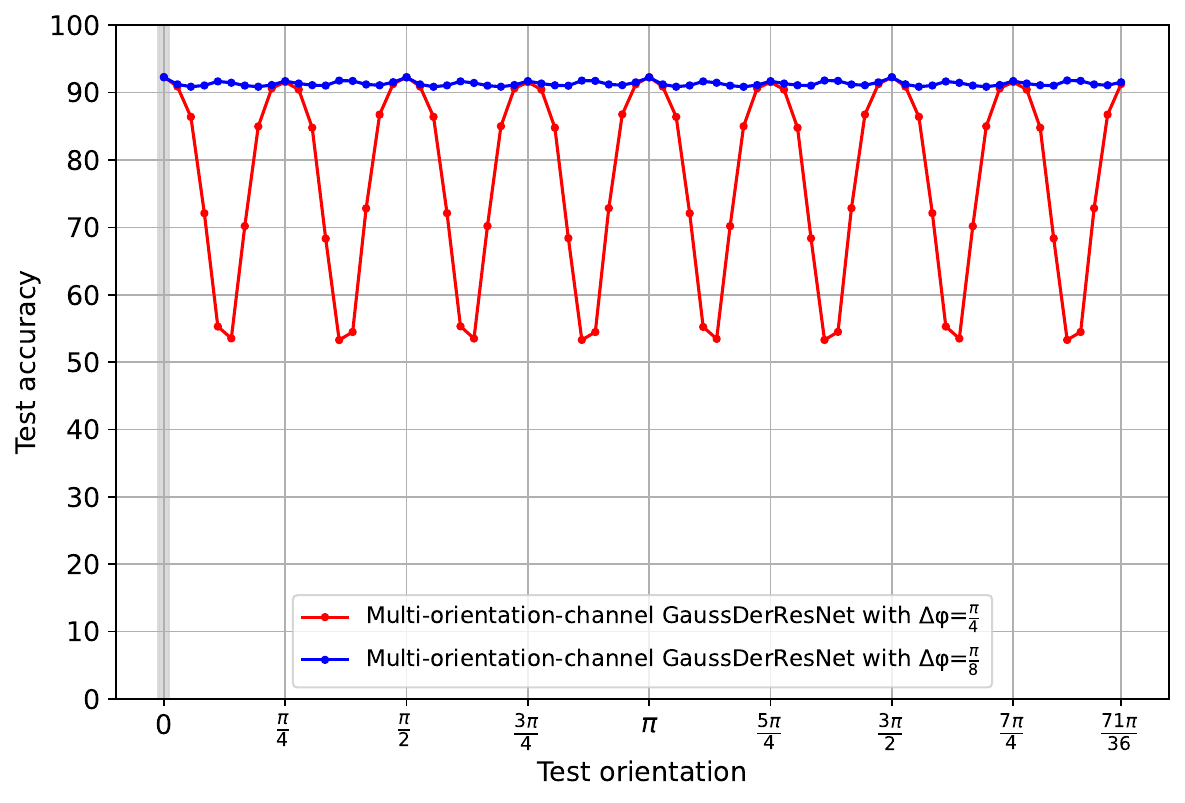}
  \end{center}
  \caption{Comparison between the orientation generalisation curves
    for the rescaled and reoriented Fashion-MNIST dataset, 
    showing the test accuracy for multi-orientation-channel GaussDerResNets 
    based on max pooling over the orientation channels, while using different
    densities of the orientation channels. The red curve corresponds to a non-dense 
    network, meaning with the spacing $\Delta \varphi = \frac{\pi}{4}$ (45 degrees) 
    between the orientation channels, while the blue curve corresponds to a spacing 
    of $\Delta \varphi = \frac{\pi}{8}$ (22.5 degrees). No spatial subsampling is used. 
    The training of the networks was done on training data for the single orientation 
    $\varphi=0$ and the size factor 1, 
    represented by the shaded grey region. The evaluation was then performed 
    on reoriented copies of the size factor 1 test set images, covering all the 
    orientations in the range $[0, 2\pi[$ with 5~degree increments.
    From the graphs, we can see that these
    multi-orientation-channel GaussDerResNets achieve very flat orientation 
    generalisation curves when the spacing between the orientation channels is sufficiently 
    dense.}
  \label{fig-gaussresnet-rot-fashion-gen-main}
\end{figure}

As can be seen in Figure~\ref{fig-gaussresnet-rot-fashion-gen-main}, 
an orientation spacing of  $\Delta \varphi = \frac{\pi}{8}$ leads to
significantly smoother generalisation properties for the intermediate
orientations, compared to using $\Delta \varphi = \frac{\pi}{4}$,
which is, on the other hand, clearly insufficient to cover the
whole orientation range. This shows that a comparably dense
spacing between the orientation channels is crucial for accurate 
prediction of rotated objects.

This demonstrates the ability of the multi-orientation-channel 
GaussDerResNets to generalise to orientations not seen during 
training, unlike regular single-channel networks, which perform 
poorly on previously unseen orientations, as demonstrated in 
Figure~\ref{fig-gaussresnet-rot-fashion-gen-extra-appendix} in 
Appendix~A.

We can also see from the graph that there is a drop of about 1.5--2~ppt 
in peak performance when using multiple orientation channels 
compared to the regular multi-scale-channel GaussDerResNets,
without expansion over the orientations of the receptive fields, as shown in 
Figure~\ref{fig-gaussresnet-subsample-comp-main}.
This decrease in performance could possibly be due to interference
caused by competing orientations for certain clothing items in the test set. 

\begin{figure}[ht]
  \begin{center}
    \includegraphics[width=0.48\textwidth]{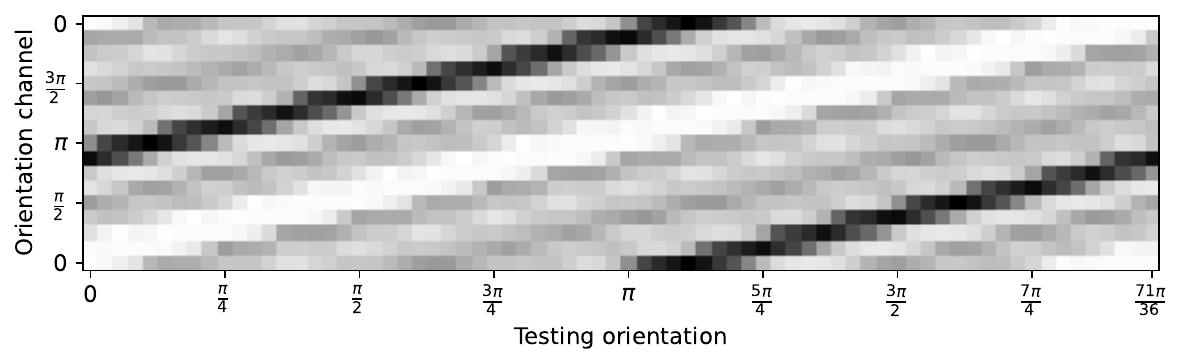}
  \end{center}
  \caption{Orientation selection histogram for a multi-orientation-channel 
    GaussDerResNet with a uniform $\Delta \varphi = \frac{\pi}{8}$
    (22.5 degrees) spacing  between the orientation channels,
    based on max pooling over the orientation channels and trained and
    evaluated on the reoriented Fashion-MNIST dataset.
    In this orientation selection histogram, the contribution to each
    orientation channel in the classification across the entire test
    set is shown on the vertical axis, for the different orientations
    of the test set as displayed along the horizontal axis.
    Note  that the row corresponding to the orientation channel $\varphi = 0$ 
    is shown twice, both at the bottom and top, to demonstrate the 
    periodic/circular nature of the histogram. In this visualisation, darker 
    regions correspond to stronger activations. We can see that the rotation 
    covariance properties of this GaussDerResNet lead to a very clear 
    linear trend, where the selected orientation channels are directly 
    related to the orientations of the test images. In this case, the network 
    notably learns to choose channels with their orientations shifted by
    approximately an angle $\pi$.}
  \label{fig-gaussresnet-rot-fashion-histogram-main}
\end{figure}

Figure~\ref{fig-gaussresnet-rot-fashion-histogram-main} shows a 
so-called orientation selection histogram for the multi-orientation-channel 
GaussDerResNet based on the spacing $\Delta \varphi = \frac{\pi}{8}$ 
between the orientation channels. For each orientation in the test set, 
shown on the horizontal axis, this orientation selection histogram 
shows how much each orientation channel is activated.
As can be seen from the graph, there is a clear linear trend, as expected from
the theory, in that the activations in the orientation channels follow
the rotations of the test data over the image domain.
This property is a direct consequence of the covariance property of
the multi-orientation-channel GaussDerResNet under rotations in 
the image domain.

This behavior is also structurally similar to corresponding scale 
selection trends in scale-selection histograms accumulated for
regular multi-scale-channel GaussDerResNets without expansions over
image orientations,
see Perzanowski and Lindeberg (\citeyear{PerLin25-JMIV,PerLin26-JMIV}). 

Interestingly, we can see that for this particular training run, the network 
automatically learned to select the orientation channel corresponding 
to the direction $\pi$ instead of 0 for the original object direction.
Thereby, the linear trend has a corresponding white peak,
corresponding to low values for the test orientation $\phi = 0$,
and assumes higher values for the orientation $\phi = \pi$.

\subsection{Joint scale and rotation generalisation on the Fashion-MNIST dataset}

\begin{figure*}[hbt]
  \begin{center}
    \begin{subfigure}{0.48\textwidth}
      \centering
      \includegraphics[width=\linewidth]{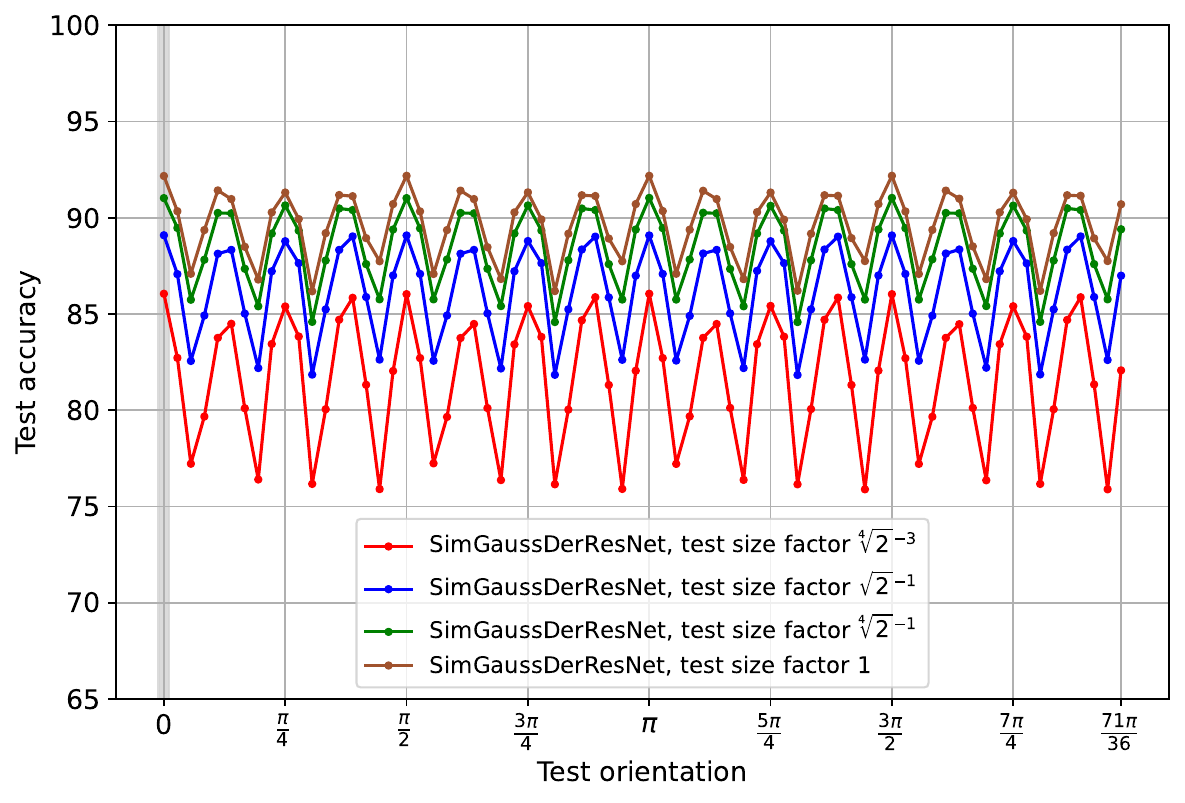}
      \caption{Orientation generalisation for small size factors}
      \label{fig:subfig-fashion-joint-gen-1}
    \end{subfigure}
    \hfill
    \begin{subfigure}{0.48\textwidth}
      \centering
      \includegraphics[width=\linewidth]{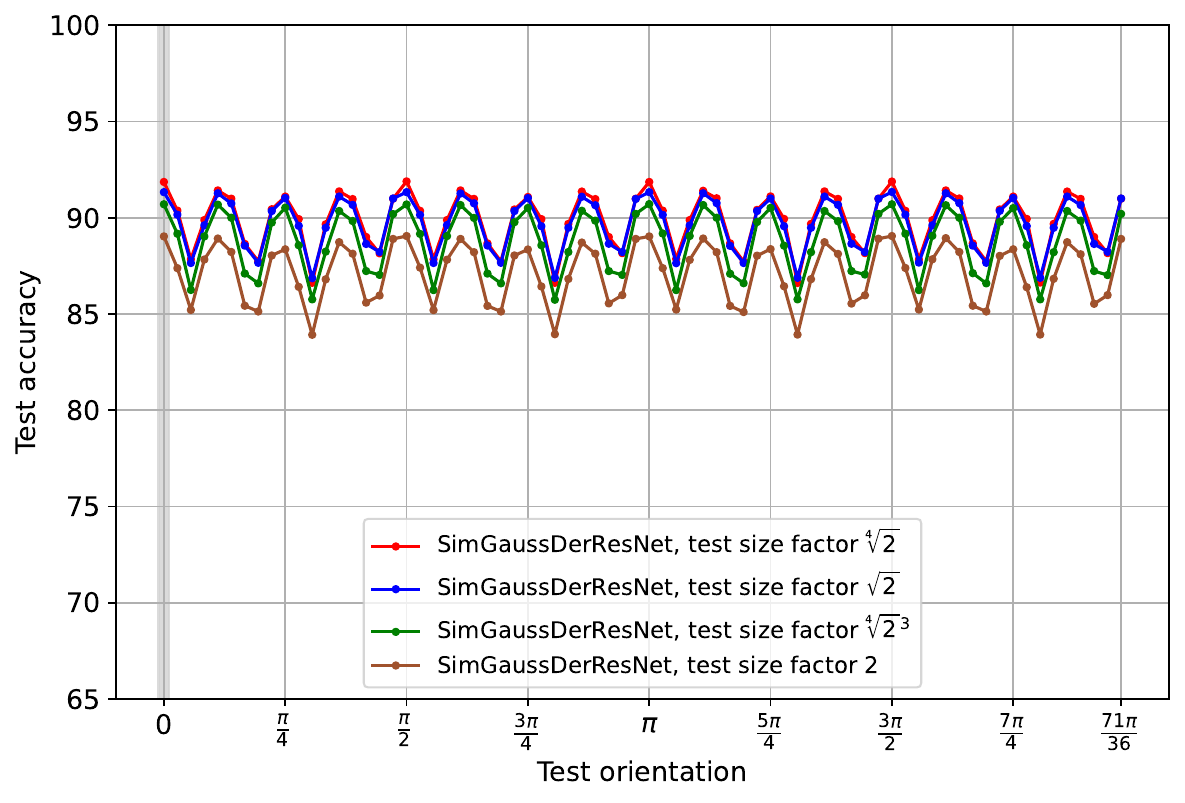}
      \caption{Orientation generalisation for large size factors}
      \label{fig:subfig-fashion-joint-gen-2}
    \end{subfigure}
  \end{center}
  
  \vspace{0.4cm} 
  
  \begin{center}
    \begin{subfigure}{0.48\textwidth}
      \centering
      \includegraphics[width=\linewidth]{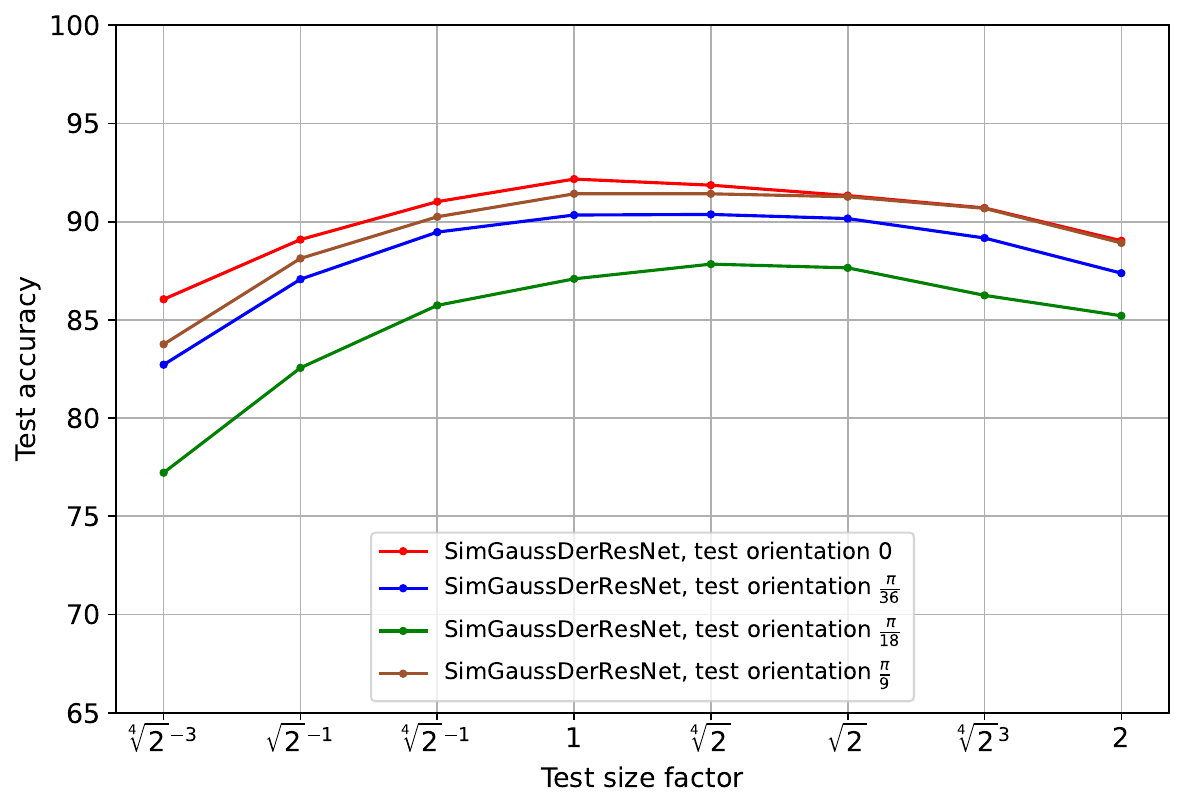}
      \caption{Scale generalisation for selected orientations}
      \label{fig:subfig-fashion-joint-gen-3}
    \end{subfigure}
    \hfill
    \begin{subfigure}{0.48\textwidth}
      \centering
      \includegraphics[width=\linewidth]{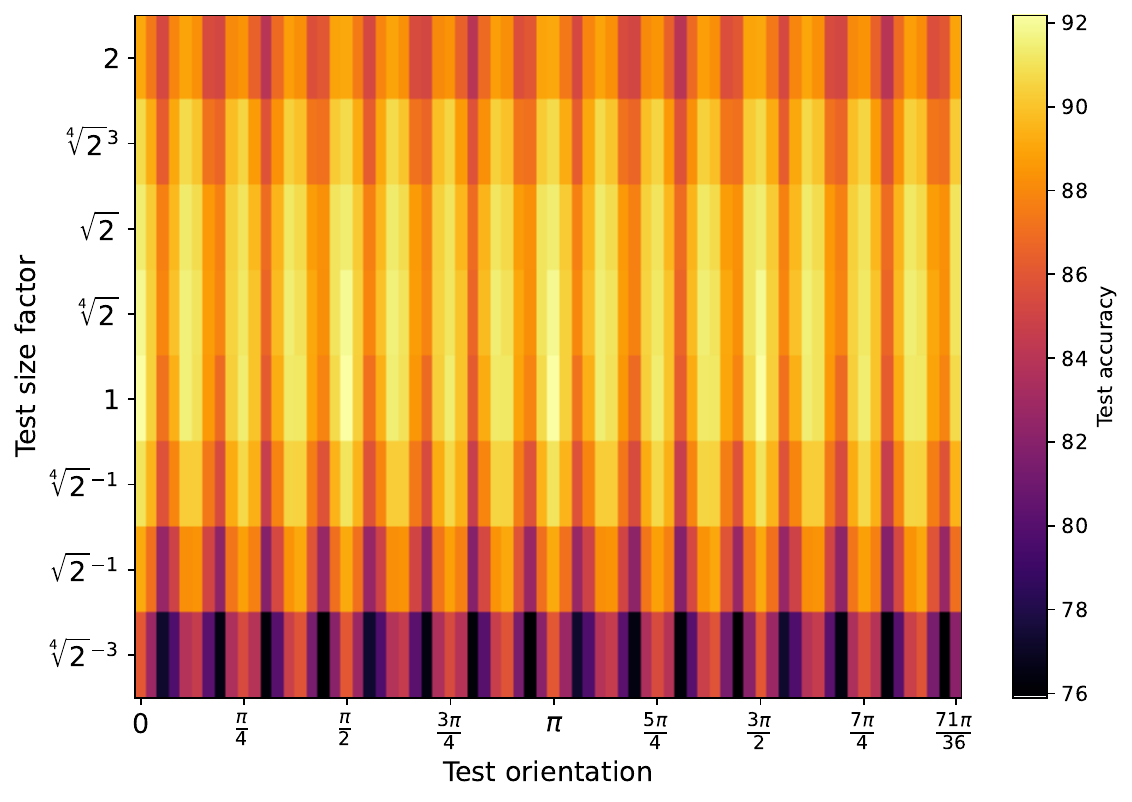}
      \caption{Joint generalisation heat map}
      \label{fig:subfig-fashion-joint-gen-4}
    \end{subfigure}
  \end{center}
  \caption{Joint scale-orientation generalisation of a SimGaussDerResNet 
    on the rescaled and reoriented Fashion-MNIST dataset, depicted in 8 
    distinct orientation-generalisation curves shown in subfigures \textbf{(a)} and 
    \textbf{(b)}, then in subfigure \textbf{(c)}~using scale generalisation curves 
    for a handful of size factors for a select number of orientations, and finally 
    summarised in subfigure \textbf{(d)}~using a heat map visualising the joint 
    generalisation across the entire range of scales and orientations.
    Specifically, subfigure \textbf{(a)} shows results for small size factors: 
    $S_x \in \{2^{-\frac{3}{4}}, 2^{-\frac{2}{4}}, 2^{-\frac{1}{4}},1\}$ and 
    \textbf{(b)} for large size factors:
    $S_x \in \{2^{\frac{1}{4}}, 2^{\frac{2}{4}}, 2^{\frac{3}{4}}, 2\}$.
    The SimGaussDerResNet is based on logsumexp scale pooling followed 
    by max orientation pooling and uses $\Delta \varphi = \frac{\pi}{8}$.
    The training data that was used only contain images with objects at size 
    factor 1 and orientation $\varphi=0$, which is indicated by the shaded grey region. 
    Evaluation was performed on test sets at all possible size factors and 
    orientations, where the orientations are uniformly spaced by $\frac{\pi}{36}$. 
    From the results, we can see that Sim(2)-invariance leads to good 
    joint-scale-orientation generalisation. Note that the vertical axes
    in the orientation and scale generalisation graphs are zoomed 
    in and do not start from 0.}
  \label{fig-fashion-gaussresnet-joint-gen}
\end{figure*}

Above, we have demonstrated that the multi-orientation-channel 
GaussDerResNet architecture, with the receptive field shapes 
expanded both over spatial scales and image orientations, is able to
(i)~for a fixed orientation generalise to previously unseen scales,
and
(ii)~for a fixed scale generalise to previously unseen orientations.
In this section, we will experimentally investigate if these abilities
can be combined, by characterising the {\em joint\/}
generalisation properties
over the similarity group of the SimGaussDerResNet architecture, 
meaning the multi-scale-and-orientation-channel GaussDerResNet,
on the rescaled and reoriented Fashion-MNIST dataset.

For this purpose, the networks use the architectural parameters and 
training settings as described in Section~\ref{sec-training-procedure}, 
with a dense orientation-channel spacing of $\Delta \varphi = \frac{\pi}{8}$ 
and a single spatial subsampling stage. The SimGaussDerResNet is 
based on logsumexp scale pooling followed by max orientation pooling. 
In theory, applying orientation pooling first is well motivated; however, 
we have found that in practice using scale pooling first does converge well.
Evaluation of the network generalisation abilities is performed across 
the entire test set range.

Figure~\ref{fig-fashion-gaussresnet-joint-gen} shows the resulting scale 
and orientation generalisation curves, across all the test orientations, 
for each one of the size factors 
$S_x \in \{2^{-\frac{3}{4}}, 2^{-\frac{2}{4}}, 2^{-\frac{1}{4}},1, 2^{\frac{1}{4}}$,$ 
2^{\frac{2}{4}}, 2^{\frac{3}{4}}, 2\}$. 

For the size factors $S_x \geq 2^{\frac{1}{4}}$, 
the scale generalisation is quite good, with relatively flat curves, with only 
3~ppt drop in performance between the size factors 1 and 2. Additionally, 
we do see a slightly larger drop of approximately 6~ppt for the smallest 
test size factor $2^{-\frac{3}{4}}$, compared to the performance at the 
scale seen during training (size factor 1), which is expected and likely caused 
by the loss of information due to the coarse subsampling of the image data.

From the figure we can also see that the shapes of the orientation 
generalisation curves differ marginally between size factors, due to 
the influence of rotational discretisation effects; however, the curves 
generally follow a near identical sinusoidal form. Furthermore, 
discretisation artefacts may also lead to the difference between peak and 
low point performance for small size factors being much higher relative 
to larger size factors, with deeper valleys present.

From the scale generalisation curves at different orientations in 
Figure~\ref{fig-fashion-gaussresnet-joint-gen}(c), we can see that the
network has good performance and scale generalisation for most orientations, 
with a notable drop in performance only observed at orientations positioned 
close to the centre between neighbouring orientation-channels.

The heat map visualising the joint generalisation across the entire range 
of scales and orientations, shown in Figure~\ref{fig-fashion-gaussresnet-joint-gen}(d), 
shows the periodic nature of the orientation generalisation, together with 
scale generalisation abilities that are good at large size factor, and dropping 
only at the smallest size factors due to discretisation effects.

\section{Architectural comparison to other similarity equivariant networks}
\label{sec-arch-comp-equiv-nets}

In the literature, various approaches have been proposed to handling 
geometric transformations in image data. In this section, we compare our
SimGaussDerResNet architecture to several other similarity-
or affine-covariant/equivariant 
approaches that incorporate prior knowledge in a theoretically motivated 
manner. In this comparison, we focus on a select handful of equivariance-centric 
approaches mainly related to group convolutions and steerable convolutional networks, 
as well as differential-invariant-based networks; we do not discuss architectures 
that are based on other approaches such as canonicalisers, feature map warps, 
data augmentation, averaging-based methods, transforming images themselves, etc.

Our SimGaussDerResNet produces jointly scale- and orientation-invariant 
predictions, by processing images through parallel scale and orientation 
channels using shared weights and scale-normalised Gaussian 
directional derivative basis filters within residual blocks, followed by 
orientation and scale pooling together with a spatial selection stage.

In general, the GaussDerResNets are closely related to steerable networks. 
In particular, the SimGaussDerResNet architecture is most closely related 
to the Rotation-Scale Equivariant Steerable Filters (RSESF) network 
proposed by Yang et al.\ (\citeyear{Yang23-MIDL}), which was inspired 
by the Gaussian derivative network approach. Both designs use directional 
derivative steering and parallel scale and orientation channels.
However, the SimGaussDerResNets have a more scale-space-inspired
construction, with 
scale-normalisation of the derivatives, scale-covariant residual blocks, and 
a spatial subsampling mechanism similar to hybrid pyramid representations. 
The SimGaussDerResNet also omits the zeroth-order basis functions
by default and can use different 
types of permutation-invariant scale pooling. The network is furthermore 
modelled as continuous, with derived theoretical characterisations of its 
covariance and selection properties, for both standard or depthwise-separable 
convolutions. The SimGaussDerResNets further provides an efficient discrete 
implementation based on separable convolutions, which combines the accurate 
discrete analogue of the Gaussian kernel with central difference operators. 
Whereas the SimGaussDerResNet is designed for image classification, Yang et al. 
incorporate their filters into a U-Net designed for image segmentation.

While steerable frameworks are well suited for complex continuous symmetries, 
group convolutions may be understood as a conceptually simpler special case 
of such general frameworks, where equivariance is achieved by directly extending 
the convolution operation to a group of transformations.
Finzi et al.\ (\citeyear{FinStaIzmWil20-ICML}) generalises the group convolution 
framework to handle continuous groups with a smooth structure (Lie groups), 
enabling equivariant learning on arbitrary continuous spatial data, including 
point clouds and non-homogeneous spaces. For a given group $G$, the approach 
first performs a lifting procedure to transform the input points to group elements 
$u_i \in G$, using the stabiliser of the origin to generate valid lifts. Next, the 
group convolution operation (LieConv) is defined as:
\begin{equation}
   \label{eq-lieconv-integral}
   h(u) = \int_G \operatorname{MLP}_{\theta}(\log(v^{-1}u)) \, f(v) \, d\mu(v)
\end{equation}
with $f$ denoting the input feature function and $\mu(\cdot)$ representing the Haar 
measure on $G$. Here, the relative group transformation between lifted 
points is mapped to the vector space defined by the Lie algebra 
$\mathfrak{g}$, providing coordinates for the continuous learnable kernel 
function parametrised by a multi-layer perceptron (MLP).
However, this formulation makes the 
computation limited to Lie groups with surjective exponential maps.
In practice, the integral in Equation~(\ref{eq-lieconv-integral}) is discretised 
and restricted to local neighbourhoods and approximated by Monte 
Carlo sampling from a correspondingly restricted Haar measure, which 
preserves equivariance.

While the LieConv operation is a quite general operation, MacDonald et 
al.\ (\citeyear{MacRamLuc22-CVPR}) generalises it to arbitrary Lie groups, 
making it compatible with the affine group. After adjusting the lifting procedure, 
this is achieved by reformulating the convolution integral to be performed 
directly on the Lie algebra, by introducing a change of variables using 
the exponential map, incorporating its Jacobian determinant and restricting 
the filter support (Equation~(11) in MacDonald et al.\ (\citeyear{MacRamLuc22-CVPR})):
\begin{equation}
   \label{eq-affconv-integral}
   (f*\psi)(u) = \int_{\mathfrak{g}} f(u \exp(-\xi)) \cdot \tilde{\psi}(\xi) \det\left(\frac{1-e^{-\operatorname{ad}_{-\xi}}} {\operatorname{ad}_{-\xi}} \right) d\xi
\end{equation}
This integral form does not require any inverse mapping back to the Lie algebra 
elements globally, which eliminates the limitations of the definition in 
Equation~(\ref{eq-lieconv-integral}). When computing the integral, a Markov 
chain Monte Carlo sampling can be used to sample from the Haar measure. 
A key drawback of Lie convolutions is that their computational cost can grow 
substantially with network depth, although other works have proposed mechanisms 
to alleviate this, see Knigge et al.\ (\citeyear{KniRomBek22-ICML}) and Mironenco 
and Forr{\'e} (\citeyear{MirFor24-ICLR}).
While the SimGaussDerResNets use standard convolution operations, unlike 
these Lie convolution methods, the transformation properties of the layers in the
continuous SimGaussDerResNets do provide a connection to Lie-group theory, 
through their covariance under continuous rotations and spatial dilations 
corresponding to the scale-rotation Lie group, with translation covariance 
handled implicitly by the convolution operations.
Evolution structures over scales in terms of Lie groups or semi-groups 
and related cascade structures are explored in
Lindeberg (\citeyear{Lin26-HybridLie-JMIV}), 
in the context of more general spatial and spatio-temporal receptive
fields based on scale-space theory.

Gao et al.\ (\citeyear{Gao22-deformation-arxiv}) proposes a
$\mathcal{RST}$-CNN, 
where again a group convolution approach is used, however limited to images and 
joint roto-scale-translation (RST) equivariance. The authors propose each learned 
filter to be expanded in a separable (orthogonal) basis, where only the coefficients 
are learned; an approach that shares some similarity to the definition
of the layers in the SimGaussDerResNets as linear combinations of Gaussian derivatives.
Interestingly, deformation stability can be promoted in this construction by truncating 
the spatial expansion to only keep low-frequency modes, as this promotes
resilience to small deformations.
Both the SimGaussDerResNet and the $\mathcal{RST}$-CNN are evaluated on 
a Fashion-MNIST dataset with variations in orientation and scale in the test set, 
although our version systematically separates the variations of object scales 
and orientations in the test set. Different training and test set splits have been 
used, so direct comparison is not possible, with the SimGaussDerResNet 
showing good generalisation properties and the $\mathcal{RST}$-CNN likely 
also having fairly good generalisation performance.

Group convolutions can help with intra-scale information combination. While the 
group convolution approach differs from the design of the
SimGaussDerResNet, we have 
considered incorporating group-convolution-like mechanisms that allow for 
processing of information by neighbouring scale channels. 
Additionally, the $\mathcal{RST}$-CNN uses max pooling over the group, which 
shares some similarities with the SimGaussDerResNets as they use channel pooling, 
with logsumexp and average pooling over scales also working well.

Affine covariance can also be achieved through differential invariant based 
methods, which have some indirect relations to our SimGaussDerResNets. 
In Li et al.\ (\citeyear{LiQiuYuxHeLin24-CVPR}), one such network 
inspired by learnable PDE methods is proposed. The idea is to define polynomial 
differential invariants for a given group, together with a normalising scheme to 
prevent division by zero, and incorporate them into a PDE-based network, called 
InvarPDE-Net.
The InvarPDE-Net is constructed out of a sequence of multiple learnable PDE systems. 
Each such PDE is symmetric, meaning that it is defined such that its
right-hand side is a 
learnable smooth function of the fundamental differential invariants of the group 
in a way that ensures equivariance to corresponding group action 
(see Equations~(5) and (12) in Li et al.\ (\citeyear{LiQiuYuxHeLin24-CVPR})):
\begin{equation}
   \frac{\partial\widetilde{\mathbf{u}}}{\partial t} = \mathbf{H}^{(t)}\circ \widehat{\mathcal{I}}_{SNDI} \left[\mathbf{u}^{(t)}\right]
\end{equation}
Here, $\widehat{\mathcal{I}}_{SNDI}$ is the set of normalised differential invariants, 
and in practice $\textbf{H}^{t}$ is parametrised by a series of learnable 
multi-layer perceptrons that the differential invariants are passed through. 
Given initial features $\textbf{u}_{0}(x)$, the feature extraction in
the InvarPDE-Net 
is computed as a PDE evolution using a discretised forward scheme.
The output of one PDE is the input of the other, with point-wise convolutions 
applied to handle any potential dimension mismatch, and the number of 
channels in such a network not depending on the size of the group. In 
practice, the authors use Gaussian derivatives to approximate the spatial 
derivatives when discretising the PDEs, which showcases how fundamental 
these computational primitives, also used in our SimGaussDerResNets, are.

The steps in the iterative process in the InvarPDE-Net can be used to define 
affine-equivariant layers. In Li et al.\ (\citeyear{LiQiuChenLin25-ICLR}) this 
idea has been extended using moving-frame theory, allowing for steerability 
and enabling handling of features corresponding to more complex group 
representations by adding a multiplication by an input dependent equivariant 
matrix into the layer definition. These approaches are closely related to previous 
works on differential invariant based networks, in particular to networks 
equivariant with respect to the special Euclidean group, see Sangalli et 
al.\ (\citeyear{SangaliBluVel22-ICIP, SanBluVel23--PMLR}), which are in part 
constructed using methods connected to scale-space theory.
Recent work also considers methods for discovery of more complex differential 
invariants using scale-space gauge frames, see Spelthan et al.\ (\citeyear{SpBeKoDePiDu26-arxiv}).
More generally, differential invariants have been used extensively in classic 
scale-space theory for feature detection and selection methods
(Lindeberg  \citeyear{Lin08-EncCompSci-short}), providing a connection to 
SimGaussDerResNets, which have layers defined using scale-normalised 
homogeneous polynomial differential expressions, although restricted to 
linear operations. See also Lindeberg (\citeyear{Lin20-JMIV}) Section~3
for a more general result concerning hierarchical and deep networks
constructed by coupling scale-normalized differential expressions
in cascade, as well as our previous work on Gaussian derivative
networks
(Lindeberg \citeyear{Lin22-JMIV},
Perzanowski and Lindeberg \citeyear{PerLin25-JMIV,PerLin26-JMIV})
based on this principle.

\section{Summary and conclusions}
\label{sec-conclusion}

We have introduced similarity-covariant Gaussian derivative 
residual networks (SimGaussDerResNets), with provable
scale-,  orientation-, and translation-invariance properties.
We have established  these properties theoretically in
the ideal continuous case for the residual blocks that
constitute the primitives in the architecture, and then 
investigated their practical implications for the discrete
implementation through experiments on the
new rescaled and reoriented Fashion-MNIST dataset.

The results demonstrate quite good generalisation properties to
image scales and orientations not present in the training set,
against a dense sampling of the testing data over image
orientations that are not in the training data.

Furthermore, we have introduced spatial subsampling stages in the
architecture, to reduce the computational and memory costs of
the SimGaussDerResNets, while largely preserving their scale
generalisation properties, as shown in ablation studies.

Overall, we propose that the SimGaussDerResNets offer a theoretically
well-founded approach to achieve robust image recognition on images
under the variabilities in image structures caused by geometric image
transformations in the similarity group.

\section*{Acknowledgements}

Computational resources were provided by the National Academic
Infrastructure for Supercomputing in Sweden (NAISS), funded by the
Swedish Research Council. Complementary GPU resources were also
provided by the PDC Center for High Performance Computing at 
KTH Royal Institute of Technology in Sweden.

\appendix
\section*{Appendix}

\section{Orientation generalisation properties of
  single-orientation-channel GaussDerResNets}
\label{app-single-chan-gaussderresnet-orient-gen}

In Section~\ref{sec-experiments}, we saw that basing the
GaussDerResNets on multiple orientation channels enables the 
network to generalise to orientations not seen during training.
In this section, we demonstrate that single-orientation-channel
GaussDerResNets do not have that ability, and that their
performance at orientations corresponding to angles not spanned
by the training data can be very poor.
 
\begin{figure}[ht]
  \begin{center}
    \textit{\quad\quad Orientation generalisation on reoriented Fashion-MNIST}
    \includegraphics[width=0.48\textwidth]{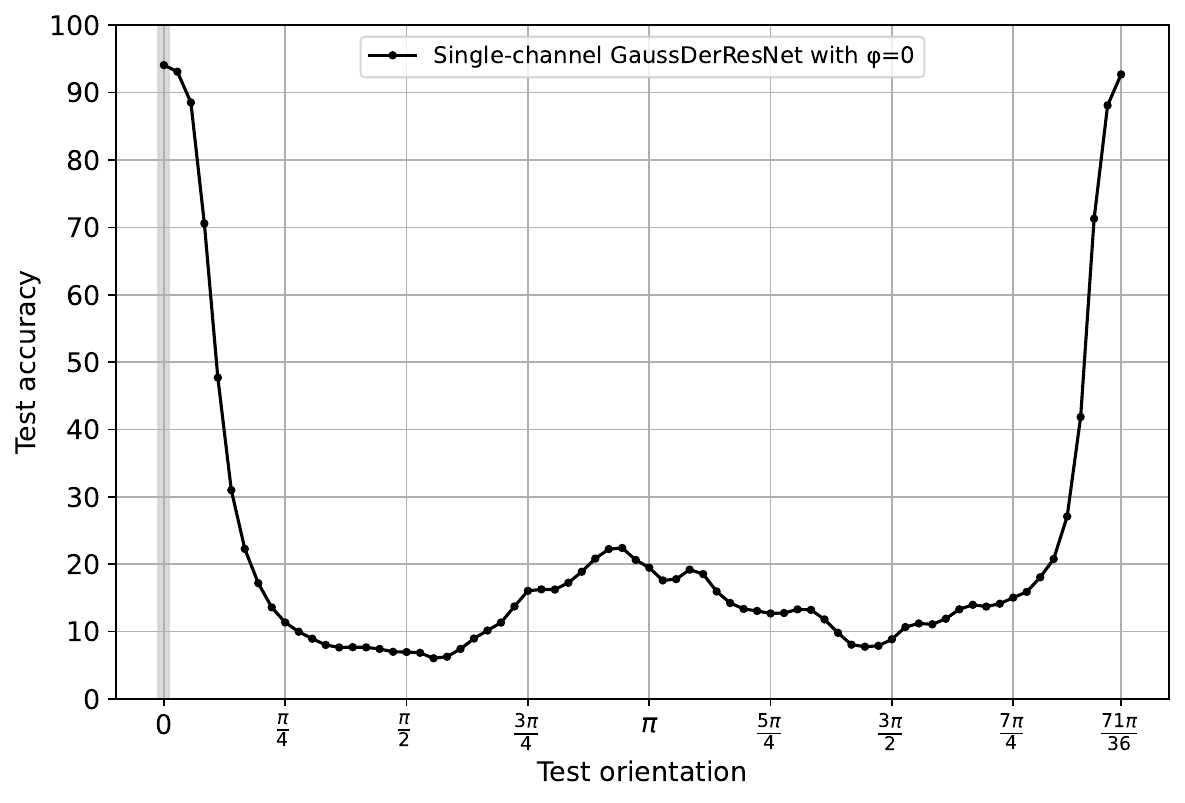}
  \end{center}
  \caption{Orientation generalisation curve for the rescaled and 
    reoriented Fashion-MNIST dataset accumulated for a
    single-scale-and-orientation-channel GaussDerResNet.
    The black curve represents a single-channel network 
    with orientation $\varphi = 0$ and $\sigma_{0} = 1$.
    The training of the network was performed on training data
    for the orientation $\varphi=0$ and the size factor 1,
    represented by the shaded grey region on the left.
    The testing was then performed on reoriented copies of the
    test set images, covering all angles in the range $[0, 2\pi[$
    in 5 degree intervals, with each copy corresponding to a 
    different orientation. The results show that the single-channel network is 
    unable to generalise to previously unseen orientations.}
  \label{fig-gaussresnet-rot-fashion-gen-extra-appendix}
\end{figure}

Figure~\ref{fig-gaussresnet-rot-fashion-gen-extra-appendix} shows 
orientation generalisation for a GaussDerResNet with a single orientation 
channel. The lower peak in performance for angles near $\pi$, which shows 
increased test accuracy at orientations opposite to the training orientation, 
may indicate that:
\begin{itemize}
\item
  A small portion of objects in the dataset contain characteristic features 
  that are symmetric to some extent along the horizontal axis. As the 
  objects in this dataset consist of rather simple features and shapes, this 
  could be quite reasonable.
\item
  The fact that second-order Gaussian derivatives are mirror symmetric, 
  while the first-order Gaussian derivatives are antisymmetric, could in part 
  explain the clearly higher (but still quite poor) test accuracy, as features 
  where contributions from the second-order derivatives may be more
  important than the first-order derivatives could then tend to
  have the object correctly classified, although it is flipped by
  180~degrees.
\end{itemize}

{\footnotesize
\bibliographystyle{Frontiers-Harvard}
\bibliography{defs,tlmac}}

\end{document}